%% file: FigArchitect-arxiv.tex
\documentclass[11pt,a4paper,logo]{googledeepmind}

\setleftlogo[180pt]{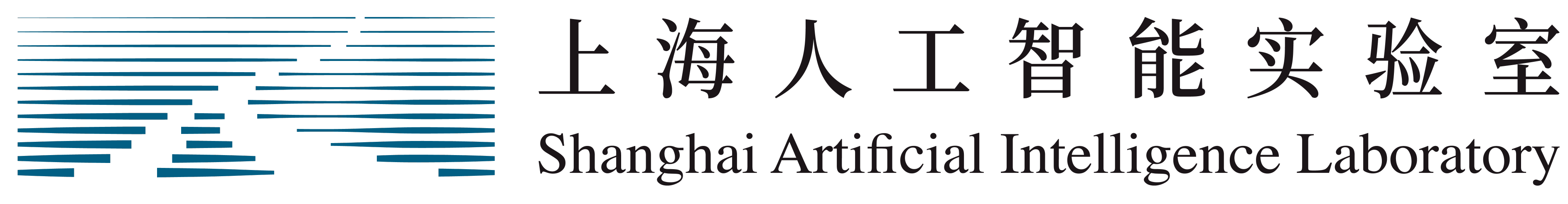}
\setrightlogo[180pt]{}
\renewcommand{\GDMRightLogo}{%
  \smash{\raisebox{-2.00pt}{%
    \includegraphics[width=106.67pt,trim=434bp 176bp 106bp 231bp,clip]{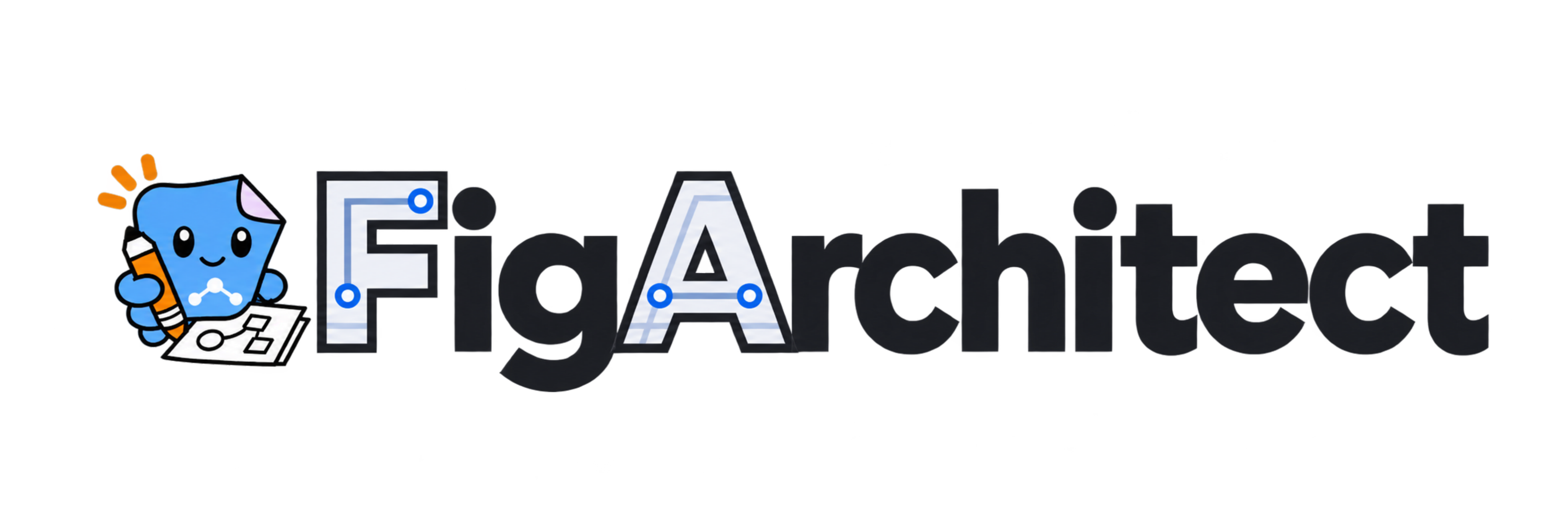}}}%
}
\usepackage[numbers,square,sort&compress]{natbib}
\usepackage{fontawesome5,fvextra,multirow,newunicodechar,placeins,subcaption,tcolorbox,upquote,xurl}
\newunicodechar{—}{---}

\title{FigArchitect: Multimodal Agent Policies for Native Editable Scientific Figure Generation}

\author[2,1,*]{Siyu Yan}
\author[3,1,4,*]{Yifan Chang}
\author[2]{Jie Zhang}
\author[5]{Shuaiqi Cheng}
\author[2]{Jieying Li}
\author[6,3]{Kang He}
\author[3]{Kaipeng Zhang}
\author[1]{Bo Zhang}
\author[2,\textdagger]{Song Guo}
\author[1,\textdagger]{Yihao Liu}

\affil[1]{Shanghai AI Lab}
\affil[2]{HKUST}
\affil[3]{SII}
\affil[4]{USTC}
\affil[5]{HKUST(GZ)}
\affil[6]{WHU}

\correspondingauthor{\textsuperscript{*}Equal contribution.\quad\textsuperscript{\textdagger}Corresponding authors.}

\hypersetup{
  pdftitle={FigArchitect: Multimodal Agent Policies for Native Editable Scientific Figure Generation},
  pdfauthor={Siyu Yan, Yifan Chang, Jie Zhang, Shuaiqi Cheng, Jieying Li, Kang He, Kaipeng Zhang, Bo Zhang, Song Guo, Yihao Liu},
  colorlinks=true, linkcolor=blue, citecolor=blue, urlcolor=blue
}

\definecolor{TemplateBlue}{RGB}{50,80,150}
\colorlet{AbstractBgColor}{TemplateBlue!12!white}
\definecolor{promptline}{RGB}{197,211,221}
\definecolor{mainResultHighlight}{HTML}{E4EDF9}
\definecolor{mainResultGain}{HTML}{007542}
\newcommand{\FigArchitectHomepage}{https://sgysy.github.io/figarchitect/}
\newcommand{\FigArchitectGitHub}{https://github.com/SGYSY/FigArchitect}
\newcommand{\promptsize}{\fontsize{8.5pt}{10.2pt}\selectfont}
\newcommand{\PromptFile}[2]{%
  \subsubsection*{#1}%
  \VerbatimInput[fontsize=\promptsize,breaklines=true,breakanywhere=true,breaksymbol={},breaksymbolleft={},breaksymbolright={},frame=leftline,rulecolor=\color{promptline},framesep=7pt,xleftmargin=7pt,tabsize=2]{#2}%
}

\begin{document}
\ifXeTeX
  
\fi
\raggedbottom

\begin{tcolorbox}[
  colback=AbstractBgColor, colframe=AbstractBgColor, arc=5pt, boxrule=0pt,
  left=8pt, right=8pt, top=4pt, bottom=4pt, parbox=false,
  width=\textwidth, before skip=0pt, after skip=5pt
]
\input{sec/0_abstract}
\maketitle
\par\vspace{3pt}
{\centering\bfseries
  \href{\FigArchitectHomepage}{\raisebox{-0.14\height}{\includegraphics[height=1em]{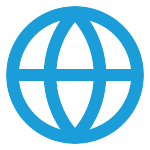}}\enspace\textcolor{black}{Homepage}}%
  \qquad\qquad
  \href{\FigArchitectGitHub}{\textcolor{black}{\faGithub\enspace GitHub}}\par
}
\end{tcolorbox}

\input{sec/cover_figure}
\clearpage
\correspondingauthor{}

\begingroup
\input{sec/1_intro}
\input{sec/2_related}
\input{sec/3_method}
\input{sec/4_evaluation}
\begingroup
\setlength{\floatsep}{6pt plus 2pt minus 2pt}
\setlength{\textfloatsep}{14pt plus 3pt minus 2pt}
\setlength{\parskip}{0.8ex}
\input{sec/5_experiments}
\endgroup
\input{sec/6_conclusion}
\par
\endgroup

\clearpage
\phantomsection
\addcontentsline{toc}{section}{References}
{\small\raggedright
\setlength{\bibsep}{8pt}
\bibliographystyle{unsrtnat}
\bibliography{main}
}

\clearpage
\input{appendix/supplementary}

\end{document}

%% file: sec/0_abstract.tex
\begin{abstract}
Scientific figures should accurately convey concepts, equations, data, and their relationships in a form that readers can understand and authors can revise. Constructing such figures requires choosing how to draw each component and revising it while keeping the surrounding layout and relationships coherent. Common generate-then-reconstruct pipelines produce whole-figure raster drafts with text-to-image models before recovering editable objects, making scientific detail and cross-stage consistency difficult to preserve. We introduce \emph{FigArchitect}, a harness in which a general-purpose multimodal model constructs and revises a persistent graphical scene. A hierarchical contract links scientific requirements to regions, components, and relationships. Using the current scene, rendered previews, and runtime diagnostics, the model selects native drawing, Python charts, or optional asset tools and decides whether to patch objects or rebuild components. The scene directly yields a native editable figure without whole-image generation or raster-to-vector reconstruction. We complement benchmark scores with publication-form and readability assessments to identify practical barriers to paper use. With Qwen3.8 Flash, FigArchitect improves Overall scores over direct SVG generation by \textbf{11.7\% and 14.1\%} on CraftBench and FigureBench. It also outperforms the flagship Codex--Astra agent on both benchmarks while \textbf{cutting estimated API cost by approximately 93\%}, from \$1.852 to \$0.121 per figure. DeepSeek also improves over direct generation. In a blinded study of 120 tasks, three reviewers give FigArchitect the \textbf{best mean rank among six systems}. These results show how state-dependent tool use and rendered feedback enable low-cost multimodal models to construct high-quality, editable scientific figures.
\end{abstract}

%% file: sec/cover_figure.tex
\noindent\begin{minipage}{\linewidth}
\centering
\captionsetup{font=small,skip=5pt}
\includegraphics[width=0.94\linewidth]{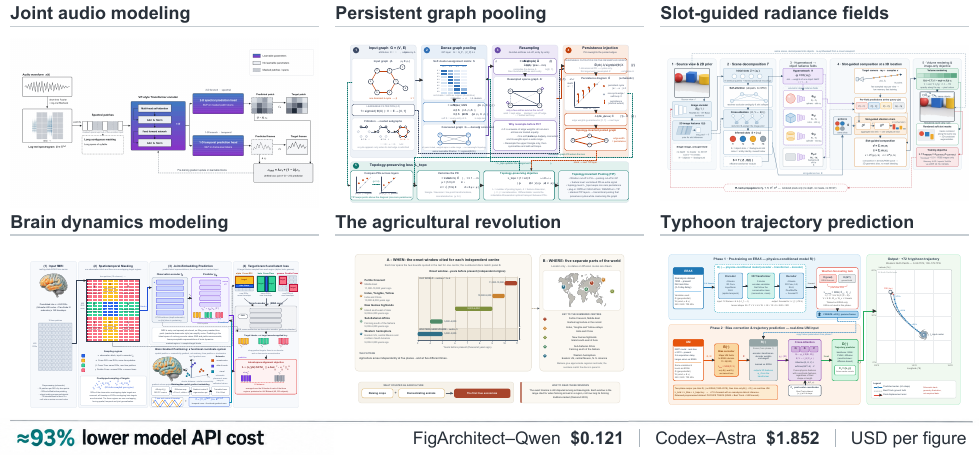}
\captionof{figure}{\textbf{Six examples generated by FigArchitect.} FigArchitect--Qwen's estimated model API cost per figure is approximately 93\% lower than that of Codex--Astra.}
\label{fig:teaser}
\end{minipage}\par

%% file: sec/1_intro.tex
\section{Introduction}

\begin{figure}[!t]
\centering
\includegraphics[width=0.85\linewidth]{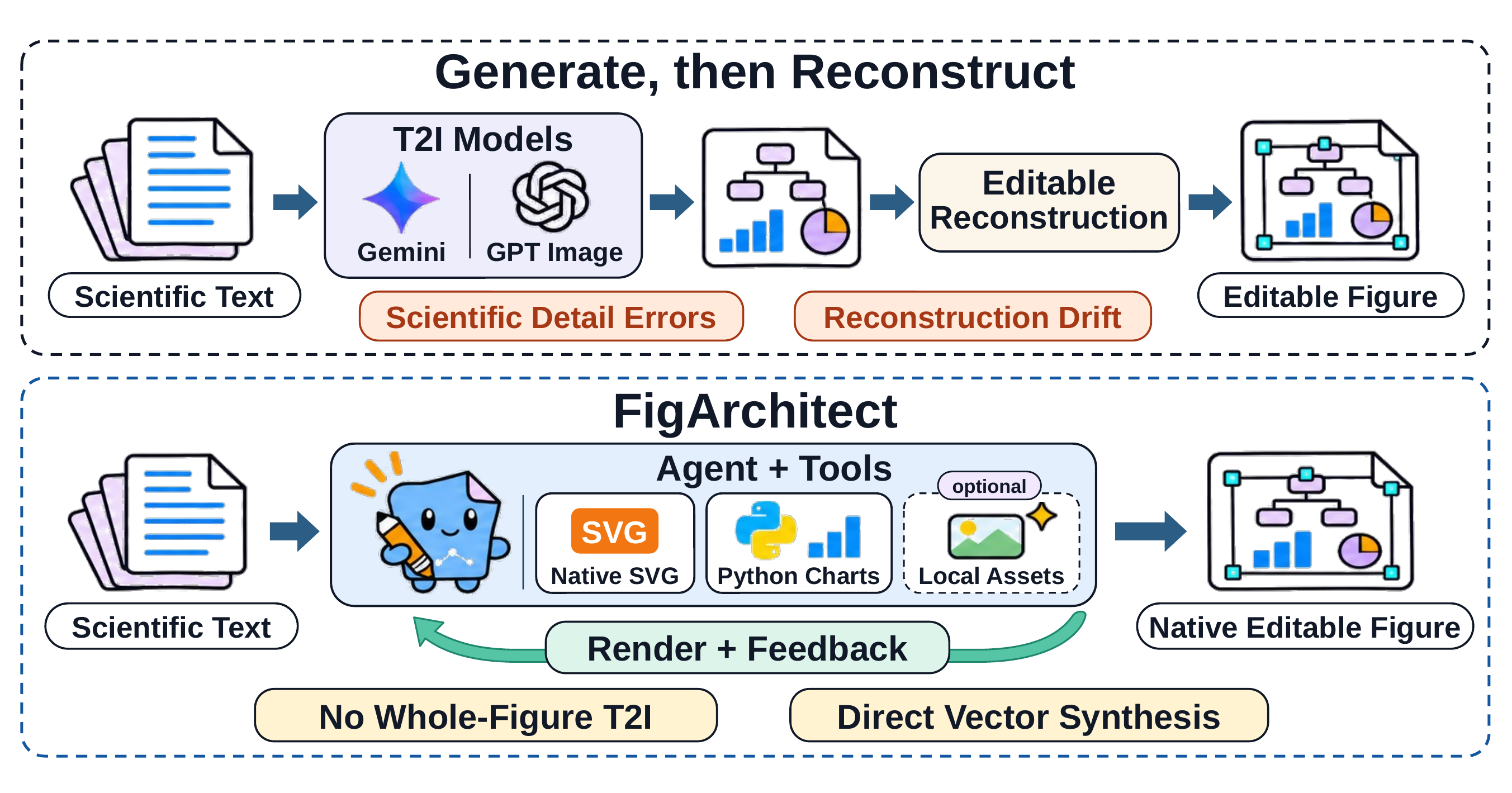}
\caption{\textbf{Paradigm comparison.} Top: Whole-image generation and reconstruction can introduce scientific errors and reconstruction drift. Bottom: FigArchitect uses tools and render feedback to construct editable objects directly.}
\label{fig:paradigm}
\end{figure}

Scientific figures communicate concepts, equations, data, and their relationships, yet authors often need to revise individual components while keeping the overall explanation coherent. PaperBanana~\cite{paperbanana2026} and AutoFigure~\cite{autofigure2026} generate whole-figure raster drafts; AutoFigure-Edit~\cite{autofigure-edit2026} and CraftEditor~\cite{crafter2026} reconstruct editable outputs from such drafts. As Figure~\ref{fig:paradigm} illustrates, image generation must preserve labels, formulas, connections, and their scientific meaning. Reconstruction must then recover individual objects, component membership, and connections from pixels, potentially preserving draft errors or introducing errors in text extraction, placement, and connector endpoints.

Direct program generation avoids raster reconstruction. FigTree~\cite{figtree2026} recursively generates and assembles SVG fragments, using hierarchical decomposition, rendered feedback, and local repair. FigArchitect shares these ingredients but organizes construction differently: a unified policy operates on one persistent scene and chooses heterogeneous tools and revision actions from its current state. The scene retains existing objects, component membership, and connections across tool calls. \textbf{How should the current figure state determine which tool to use, which objects to modify, and when to rebuild a component?}

We introduce \emph{FigArchitect}, a harness for sequential tool decisions in an executable graphical environment. A general-purpose multimodal model acts as a unified construction policy. It first establishes a \emph{hierarchical contract} specifying the scientific content and relationships assigned to regions and components, then selects native drawing, Python charts, or optional local-asset tools according to the current figure state. The harness executes actions, maintains \emph{addressable objects} that can be individually located and edited, and returns renders with \emph{localized diagnostics} identifying issues and locations. This feedback guides object or component revisions without restarting construction.

Aggregate benchmark scores summarize overall quality but can conceal obstacles to paper use. Informative outputs may resemble presentation pages or have illegible labels at normal viewing size. We assess \emph{publication form}---suitability as an embedded paper figure---and \emph{readability}---legibility of essential text, symbols, and connections. Each issue includes severity, location, and evidence. A blinded six-method ranking study compares readers' overall preferences under the same scientific context.

Across 59 CraftBench and 300 FigureBench tasks, FigArchitect--Qwen uses Qwen3.8 Flash~\cite{qwen38flash2026} as both policy and visual critic and improves Overall scores over Qwen Direct SVG by \textbf{11.7\% and 14.1\%}, respectively. Compared with Codex--Astra~\cite{codex2025,gpt6astra2026}, it achieves higher quality on both benchmarks with approximately \textbf{93\% lower estimated model API cost}, at \$0.121 versus \$1.852 per figure. On the shared 120-task subset, outputs with evident publication-form or readability constraints decrease from \textbf{70 to 20}. Three reviewers give it the best mean rank among six systems with a mean rank of \textbf{1.875}, ranking it above Codex--Astra in \textbf{75.0\%} of their rankings.

\paragraph{Contributions.}
\noindent\textbf{(1) A scientific figure construction harness with multimodal agents as policies.} We provide a unified execution environment in which a general-purpose multimodal model selects heterogeneous tools according to the current figure state and constructs and revises native editable objects under a hierarchical contract.

\noindent\textbf{(2) Publication-form, readability, and human-preference assessment.} We assess delivered figures through severity grades, issue locations, and visible evidence, and compare readers' overall preferences through blinded rankings of the same scientific tasks. These assessments complement benchmark scores with evidence about suitability for paper use.

\noindent\textbf{(3) Strong quality, cost, and human-preference results.} FigArchitect improves over direct generators, coding agents, and specialized systems on two benchmarks, reduces estimated model API cost by approximately \textbf{93\% relative to Codex--Astra}, and receives the best mean human rank among six systems. Model-transfer and ablation experiments examine the mechanisms behind these gains.

%% file: sec/2_related.tex
\section{Related Work}

\subsection{Scientific Figure Generation and Harnesses}

Scientific figure generation combines content selection, visual composition, and iterative refinement. Interactive tool use connects reasoning to environmental observations in ReAct~\cite{react2023}; CodeAct composes tools through executable code~\cite{codeact2024}. VISPROG applies modular program execution to visual reasoning~\cite{visprog2023}. Sage-A1.5 learns to delegate subtasks and verify intermediate results~\cite{sagea152026}, and AgentRM uses a learned reward model to guide test-time search~\cite{agentrm2025}. PaperBanana coordinates reference retrieval, planning, styling, raster rendering, and self-critique through specialized agents~\cite{paperbanana2026}. AutoFigure builds and refines a symbolic layout before aesthetic image synthesis and text post-processing~\cite{autofigure2026}. Crafter explores candidate plans and evolves a structured specification through critic-guided revision; its CraftEditor applies a related harness to editable reconstruction~\cite{crafter2026}.

Other systems operate through drawing programs or software interfaces. FigAgent creates, evolves, and orchestrates reusable drawing middleware~\cite{figagent2026}. SciFig separates planning, layout, component generation, and feedback to produce editable figures~\cite{scifig2026}. VisPainter coordinates manager, designer, and toolbox agents around drawing software~\cite{vispainter2025}, while EvoDesign combines editable canvas manifests, geometric checks, and visual critique with evolving design expertise~\cite{evodesign2026}. FigArchitect studies a unified construction policy that chooses actions from the current graphical state, with native drawing, plotting, and local assets exposed as heterogeneous tools.

\subsection{Editable and Programmatic Construction}

Graphics programs provide explicit control over objects and their relationships. AutomaTikZ, DeTikZify, and TikZero study text- or image-conditioned graphics program synthesis with TikZ~\cite{automatikz2023,detikzify2024,tikzero2025}, and DiagramAgent addresses structured diagram generation and editing~\cite{diagramagent2025}.

MatPlotAgent uses code execution and visual feedback for scientific plotting~\cite{matplotagent2024}. Plot2Code and ChartMimic evaluate chart-to-code generation~\cite{plot2code2025,chartmimic2025}. A complementary route reconstructs objects from raster drafts. AutoFigure-Edit combines reference-guided image synthesis, asset extraction, an SVG scaffold, and asset injection~\cite{autofigure-edit2026}. Edit Banana similarly extracts diagram elements to support editable reconstruction~\cite{editbanana2026}. AnyText improves text rendering in image generation and editing~\cite{anytext2023}, and DataEvolver uses feedback from rejected samples to improve training data for text-rich image generation~\cite{dataevolver2026}. LoopFit uses feedback from earlier passes to refine image-patch representations within a pretrained diffusion transformer~\cite{loopfit2026}.

FigTree is particularly close to our setting: it directly constructs editable scientific figures from papers through recursive SVG generation, fragment assembly, and a render--critic loop~\cite{figtree2026}. \textbf{Both methods use native structure, hierarchy, and rendered feedback.} Their execution organization differs. FigTree delegates local programs through a multi-agent tree and merges the returned fragments. FigArchitect maintains one persistent object state over which a unified policy selects construction, plotting, inspection, and repair tools according to the current result. Our question concerns these state-dependent tool decisions, rather than the presence of native SVG or local feedback alone. See2Think studies how multimodal models use intermediate visual states~\cite{see2think2026}, motivating our investigation of how a policy uses rendered feedback during construction.

\subsection{Benchmarks and Evaluation}

General image-generation evaluation measures compositionality, faithfulness, and text--visual alignment through benchmarks and question-answering models~\cite{geneval2023,tifa2023,vqascore2024}. ArtiMuse pairs aesthetic scores with fine-grained explanations~\cite{artimuse2026}, and UniPercept extends perceptual assessment to image quality, structure, and texture~\cite{unipercept2026}. Scientific-figure benchmarks place additional emphasis on scientific relationships and visual explanation. SridBench covers research illustration drawing, FigureBench spans multiple document sources, and CraftBench supports diverse scientific-figure inputs~\cite{sridbench2025,autofigure2026,crafter2026}. IGenBench evaluates infographic reliability, and SciFlow-Bench measures structure-aware scientific diagram generation~\cite{igenbench2026,sciflowbench2026}.

Interactive refinement and reconstruction introduce further concerns: PaperBanana-Interact evaluates multi-turn human feedback, while ReFigBench studies reconstruction into editable PowerPoint artifacts~\cite{paperbanana-interact2026,refigbench2026}. We complement overall benchmark quality with localized publication-form and readability diagnoses, then assess suitability for paper use through blinded rankings of the same scientific tasks. This separates an output's scientific content from specific obstacles to incorporating it into a paper.

%% file: sec/3_method.tex
\section{FigArchitect}
\label{sec:method}

\subsection{Multimodal Agents as Construction Policies}

FigArchitect treats scientific figure construction as sequential decision-making in the executable graphical environment shown in Figure~\ref{fig:harness_overview}. Given scientific text and figure requirements $x$, a fixed-parameter multimodal model serves as policy $\pi_\theta$. At each step, it selects a tool and its arguments from the current construction context. The harness executes the action, maintains graphical state, and returns the result. This division lets the model reason about scientific content and visual decisions while the runtime provides explicit objects, rendering, and validation.

The persistent figure state $S_t=(\mathcal{A}_t,Z_t,L_t,E_t)$ includes a \emph{contract} $\mathcal{A}_t$ that specifies what the figure must express and how its regions and components relate. The \emph{scene} $Z_t$ stores the objects that implement the contract, including text, geometry, styles, and connections.

\clearpage
\linespread{0.935}\selectfont
\setlength{\parskip}{0.8ex}
\noindent\begin{minipage}{\linewidth}
\centering
\includegraphics[width=\linewidth]{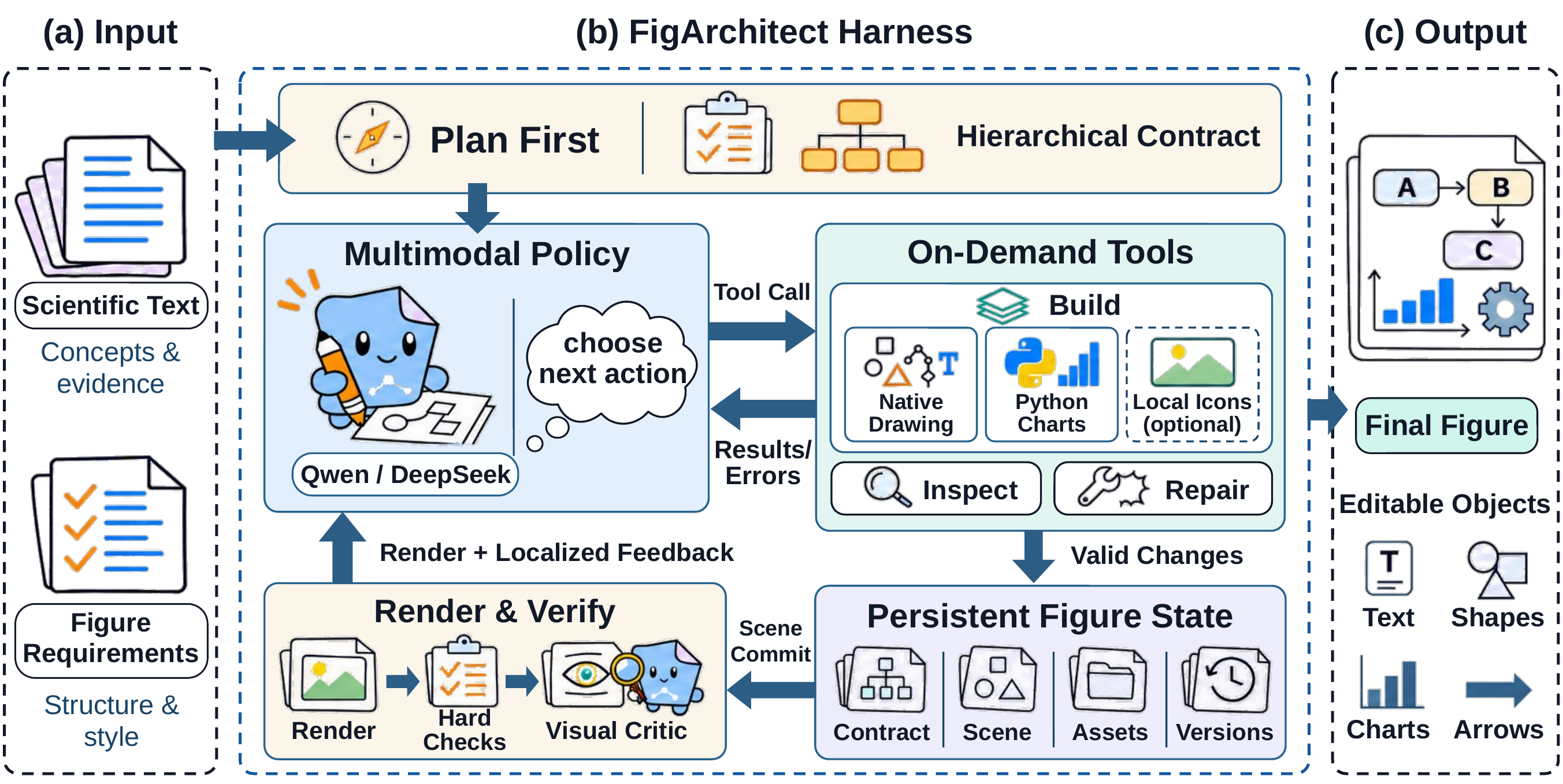}
\captionof{figure}{\textbf{The FigArchitect harness.} (a) Scientific input. (b) A multimodal policy establishes a contract, selects construction tools, and revises the figure using rendered and localized feedback. (c) Final editable output.}
\label{fig:harness_overview}
\end{minipage}\par

Asset bindings $L_t$ associate optional local images with declared slots, and evidence $E_t$ stores candidate versions, renders, diagnostics, and critic reports.

The harness assembles context $C_t$ from the input, construction phase $\sigma_t$, state summaries, and tool history $H_t$. The policy chooses an action from the currently permitted tools $\mathcal{U}_t$:
\begin{equation}
\begin{aligned}
C_t &= \text{Context}(x,\sigma_t,S_t,H_t),\\
a_t &= \pi_\theta(C_t),\qquad a_t\in\mathcal{U}_t,\\
(S_{t+1},o_{t+1}) &= \text{Execute}(S_t,a_t).
\end{aligned}
\end{equation}
Accepted writes update the persistent state; rejected writes return actionable errors. Read and compute tools return observations without changing the scene. The initial phase requires a contract before scene construction. Thereafter, the policy receives the current scene summary, latest render, and localized feedback, and decides whether to build, inspect, or repair. These actions are callable capabilities rather than stages that must each run once in a fixed sequence.

\subsection{Hierarchical Contracts and On-demand Tools}

\paragraph{Hierarchical construction contract.} The policy organizes scientific content into regions, components, and semantic relationships. Regions define the main explanatory units; components group related text and graphics; relationships specify how units connect. The contract records reading order, spatial extent, component attribution, and representation requirements. Stable identifiers allow the policy to connect a scientific requirement to the objects that implement it and to locate the corresponding evidence during inspection.

The contract also constrains revision scope. Object patches target the affected regions, while component rebuilding replaces the objects inside named components and preserves their declared boundaries and surrounding connections. If an issue requires a change to scientific organization rather than geometry alone, the policy updates the contract before rebuilding the affected region. This separates a change in what the figure should show from a change in how an existing component is drawn.

\paragraph{Heterogeneous construction tools.} Native drawing represents text, shapes, paths, and connectors directly as editable objects. The Python chart tool translates numerical data and chart specifications into native primitives. Optional local-asset tools supply visual elements for declared slots when a local depiction is more appropriate than geometric drawing. Such assets remain replaceable image objects within an otherwise native scene. The policy selects these tools according to the content and current construction needs, rather than routing every component through an image generator.

\paragraph{Persistent state and execution.} Objects retain their identifiers, styles, component attribution, and connection endpoints across tool calls. A call can create a complete scene or change several related objects; the runtime executes multiple calls in dependency and write order. Valid commits preserve a new version so later actions continue from the resulting state. Inspection and repair therefore operate on the same figure that will be exported, avoiding a separate reconstruction stage. Tool interfaces and validation rules are detailed in the supplementary material.

\subsection{Rendered Feedback and Local Revision}

After each valid scene commit, the runtime assembles the scene and asset bindings into SVG, renders it, and runs deterministic checks on object references, canvas boundaries, text geometry, and connections. These checks identify structural problems but cannot fully judge scientific communication. The harness therefore invokes the same base model in a separate critic context, with access to the rendered image, scientific input, contract summary, and hard-check findings:
\begin{equation}
\begin{aligned}
I_k &= \text{Render}(Z_k,L_k),\\
d_k &= \text{Critic}_\theta(x,\text{Summary}(\mathcal{A}_k),I_k,D_k^{\text{hard}}).
\end{aligned}
\end{equation}

The critic reports an overall quality rating and localized issues with reasons and suggested revision scopes. It does not modify the scene. The policy translates this feedback into actions: an undersized label may require an object patch, whereas a missing relationship may require contract revision and component rebuilding. The runtime then renders and checks the new version. \textbf{The loop closes on the rendered figure, so subsequent decisions respond to visible results rather than code validity alone.}

The evaluated configuration allows up to two successful model-driven revision transactions within one construction trajectory. Each candidate is saved together with its contract, scene, assets, and critique. The internal selection score is the visual critic's overall 0--100 quality rating, based on scientific fidelity, legibility, and visual organization; the harness retains the highest-rated exportable candidate and restores its matching state for delivery. This internal rating is separate from the external benchmark and constraint assessments, which are applied after construction and are never fed back into the policy.

%% file: sec/4_evaluation.tex
\begin{figure}[!t]
\centering
\includegraphics[width=\linewidth]{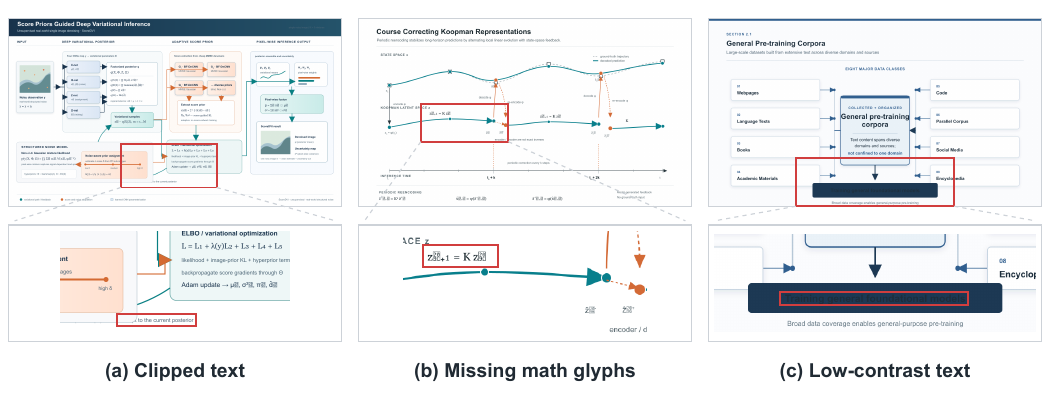}
\caption{\textbf{Examples of readability constraints.} (a) Explanatory text occluded by a panel. (b) Missing mathematical glyphs. (c) Low-contrast labels. Red boxes mark the affected regions. All examples are outputs of Codex--Astra in our evaluation.}
\label{fig:evaluation_protocol}
\end{figure}

\section{Publication-Form and Readability \mbox{Constraints}}
\label{sec:evaluation}

Benchmark scores summarize scientific and visual quality, but do not directly explain why a candidate may be difficult to use as a paper figure. We assess two complementary constraints. \emph{Publication-form constraints} identify presentation- or lecture-page conventions---such as a dominant page headline, pervasive cards, or extensive prose---that compete with the figure's role as an embedded scientific explanation. Necessary scientific panels and concise titles do not alone constitute a constraint. This assessment concerns editorial form, not canvas dimensions or aspect ratios. \emph{Readability constraints} identify core labels, symbols, or connections that are difficult to read because of overlap, clipping, missing glyphs, small text, or low contrast, as illustrated in Figure~\ref{fig:evaluation_protocol}.

A Gemini 3.8 Flash~\cite{gemini38flash2026} judge assigns each constraint a severity of 0, 1, 2, or 3, corresponding to none, minor, evident, or critical. Every nonzero judgment includes a bounding box, a reason, and visible evidence. Assessment uses the full delivered figure fitted into a fixed 1063$\times$1004-pixel preview, preserving its aspect ratio. This common viewing condition makes the diagnoses comparable across methods. We report evident-to-critical cases, with severity $\geq2$, on the same 120-task subset used for controlled comparisons: 20 CraftBench and 100 FigureBench tasks.

\paragraph{Human evaluation.} Three researchers, all holding doctoral degrees, rank the outputs of six methods for all 120 tasks, giving a complete ordering from the best rank of 1 to the worst rank of 6 by suitability as a paper figure. Method names are hidden, and the scientific context is held fixed within each task. We average ranks across tasks and reviewers and report first-place frequency, top-two frequency, and preferences inferred from the rankings. Each task and reviewer receives equal weight. Section~\ref{sec:human_ranking} presents the results; the supplementary material reports reviewer agreement and uncertainty estimates.

%% file: sec/5_experiments.tex
\begin{figure}[!t]
\centering
\includegraphics[width=\textwidth]{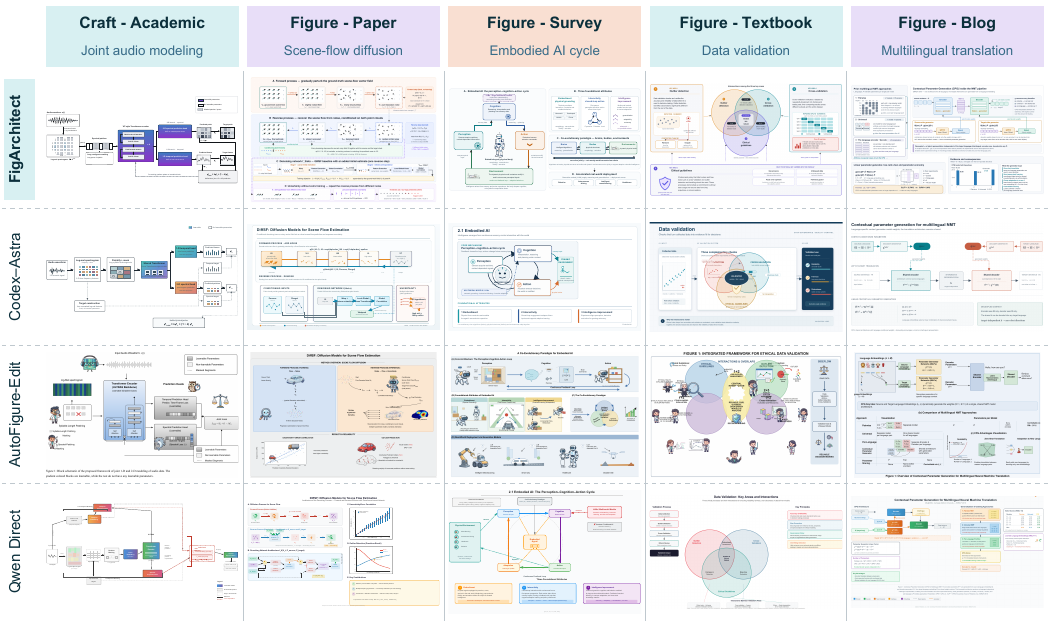}
\caption{\textbf{Qualitative comparison on five task sources.} Columns show CraftBench academic and FigureBench paper, survey, textbook, and blog tasks. All methods receive the same scientific input within each column. Rows show FigArchitect--Qwen, Codex--Astra, AutoFigure-Edit, and Qwen Direct.}
\label{fig:qualitative}
\end{figure}

\section{Experiments}
\label{sec:experiments}

\input{tables/tab1_main}

\subsection{Experimental Setup}

\paragraph{Benchmarks and tasks.} We evaluate on 59 text-only academic tasks from CraftBench~\cite{crafter2026} and all 300 FigureBench tasks~\cite{autofigure2026}, covering 359 tasks in total. FigureBench spans paper, survey, textbook, and blog sources. For model transfer, ablations, constraint assessment, and human evaluation, we use a shared 120-task subset comprising 20 CraftBench and 100 FigureBench tasks.

\paragraph{Compared systems.} The direct baselines are Qwen Direct SVG~\cite{qwen38flash2026} and GPT-6 Astra Direct~\cite{gpt6astra2026}. Codex--Astra~\cite{codex2025,gpt6astra2026} uses a general-purpose coding agent. AutoFigure-Edit~\cite{autofigure-edit2026}, Crafter~\cite{crafter2026}, and FigTree~\cite{figtree2026} use specialized figure workflows. FigArchitect uses Qwen as both policy and critic, with DeepSeek~\cite{deepseek41flash2026} for transfer. Crafter and FigTree cover all 59 CraftBench tasks. To limit generation costs, we run both on the shared 100 FigureBench tasks.

\paragraph{Evaluation and cost.} Gemini 3.8 Flash~\cite{gemini38flash2026} evaluates the outputs using each benchmark's quality criteria. CraftBench uses its 3:1.5:1 weighted total, and FigureBench Overall averages eight dimensions. Table~\ref{tab:main_results} reports all three CraftBench criteria and three representative FigureBench dimensions---accuracy, completeness, and clarity---alongside each benchmark's Overall score. Model API cost is estimated from recorded usage at official prices and includes the policy, critic, and revision calls within a construction trajectory. External evaluation is excluded. Error bars in the figures denote 95\% task-bootstrap confidence intervals; calculation details are provided in the supplementary material.

\subsection{Main Results}

\textbf{FigArchitect leads the full-benchmark comparisons.} Table~\ref{tab:main_results} reports scores of 7.168 on CraftBench and 8.468 on FigureBench, 6.1\% and 6.4\% higher than Codex--Astra, respectively. It also outperforms Astra Direct, which scores 6.810 and 8.007, despite using a lower-cost controller. Astra Direct slightly outperforms Codex--Astra on both benchmarks, suggesting that a general-purpose coding agent alone offers little benefit for scientific figure generation. Relative to Qwen Direct, the same base model scores 11.7\% higher on CraftBench and 14.1\% higher on FigureBench.

On the full CraftBench split, Crafter scores 6.436 and one-round FigTree scores 5.570. FigArchitect--Qwen also leads the matched comparison on the shared 100-task FigureBench subset (Table~\ref{tab:supp-figurebench-shared}). Figure~\ref{fig:qualitative} shows mechanism diagrams and figures combining prose, charts, and conceptual relationships.

\begin{figure}[!t]
\centering
\includegraphics[width=\textwidth]{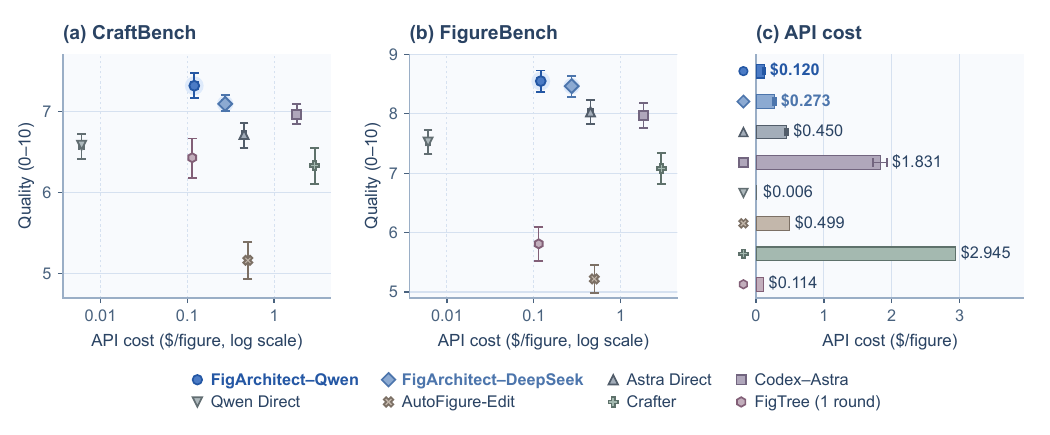}
\caption{\textbf{Quality and model API cost on shared tasks.} Quality uses 20 CraftBench and 100 FigureBench tasks. Costs use pooled usage where available, including FigTree's original one-round batch. AutoFigure-Edit and Crafter use configuration estimates.}
\label{fig:cost_quality}
\end{figure}

\textbf{Higher quality comes with lower model API cost than Codex--Astra.} Across the full evaluation, FigArchitect--Qwen averages \$0.121 per figure, compared with \$1.852 for Codex--Astra, an approximately 93\% reduction. Figure~\ref{fig:cost_quality} compares quality and cost on the 120 shared tasks. On this subset, the Qwen and DeepSeek variants of FigArchitect average \$0.120 and \$0.273 per figure, respectively, compared with \$1.831 for Codex--Astra. The FigTree comparison uses the limited generation budget described in Section~\ref{sec:figtree-comparison}, which caps revision at one round.

\begin{table}[!t]
\input{tables/tab2_controller}
\end{table}

\subsection{Controller Transfer}

To test whether the execution organization depends on Qwen, we replace both the policy and critic with DeepSeek while retaining the same tools and state representation. Table~\ref{tab:controller_transfer} compares each model's direct and harness-based outputs on the shared 120-task subset. Relative to direct generation with the same model, Qwen scores 11.1\% higher on CraftBench and 13.6\% higher on FigureBench. DeepSeek scores 4.0\% and 4.8\% higher, respectively.

\textbf{Both controllers benefit from the harness}, with larger gains for Qwen. The results support transfer of the construction organization across models, while showing that the magnitude of improvement depends on the model and task source. FigArchitect supplies an execution environment and feedback loop rather than replacing the controller's scientific understanding or visual judgment.

\begin{table}[!t]
\input{tables/tab4_supplementary}
\end{table}

\subsection{Construction Mechanisms}

\noindent\begin{minipage}[t]{0.46\linewidth}
\vspace{0pt}
\input{tables/tab3_ablation}
\end{minipage}\hfill
\begin{minipage}[t]{0.51\linewidth}
\vspace{0pt}
Table~\ref{tab:ablation} tests three variants that flatten the contract, limit construction to native drawing without Python charts or local assets, or withhold the critic's detailed issue explanations and suggested edits from the controller. \textbf{The full harness scores best on both benchmarks.} Flattening the contract has the largest effect on FigureBench, where long multi-section sources rely more heavily on hierarchical decomposition into regions and components.
\end{minipage}\par

Removing heterogeneous tools has the largest effect on CraftBench, where data plots and local semantic icons play a larger role. Withholding critic details reduces mean scores from 7.314 to 7.041 on CraftBench and from 8.550 to 8.443 on FigureBench.

\subsection{Publication Form and Readability}

Table~\ref{tab:supplementary} compares the two constraints at severity $\geq2$ on the same 120 tasks. \textbf{FigArchitect reduces the proportion of outputs affected by either constraint from 58.3\% to 16.7\%.} Publication-form cases fall from 67 to 19, while readability cases fall from 8 to 2. The largest change concerns publication form: the harness more often organizes the output as a focused scientific figure rather than a self-contained presentation page.

All evident-to-critical cases occur in FigureBench. Publication-form flags decrease from 50 to 14 on paper tasks, 4 to 1 on surveys, 9 to 2 on textbooks, and 4 to 2 on blogs. Its text-rich sources can encourage prominent headlines, repeated cards, or long explanations that compete with a figure's role in a paper. Readability assessment captures distinct local problems such as occluded text, missing symbols, and low contrast.

\subsection{AutoFigure-Edit with the Same Controller}

Both workflows use Qwen3.8 Flash and receive the same scientific input on each of the 120 tasks. The adapted AutoFigure-Edit uses Qwen-Image-2.1~\cite{qwenimage21_2026} for raster drafts.

\noindent\begin{minipage}[t]{0.485\linewidth}
\vspace{0pt}
Table~\ref{tab:afed_qwen} compares the workflows with the same controller. AutoFigure-Edit generates a full-image draft and reconstructs it as editable objects. FigArchitect creates components within an editable scene, where the policy can revise individual objects and request images for local asset slots. Relative to AutoFigure-Edit, FigArchitect scores \textbf{33.9\% higher on CraftBench} and \textbf{10.7\% higher on FigureBench}.
\end{minipage}\hfill
\begin{minipage}[t]{0.485\linewidth}
\vspace{0pt}
\input{tables/tab5_afed_qwen}
\end{minipage}\par

\subsection{FigTree under a Limited Generation Budget}
\label{sec:figtree-comparison}

Two preliminary runs found the released FigTree revision budget expensive. In our pilot with up to three repairs per node, recorded generation costs totaled \$68.15 across 12 attempted tasks, including retries. On eight matched tasks, the multi-round and one-round configurations scored 6.448 and 6.408, respectively. Given the cost and the small score difference in this pilot, we use one revision round for the benchmark results. Section~\ref{supp:figtree-budget} details both settings.

\subsection{Human Evaluation}
\label{sec:human_ranking}

\noindent\begin{minipage}[t]{0.43\linewidth}
\vspace{0pt}
\centering
\includegraphics[width=\linewidth]{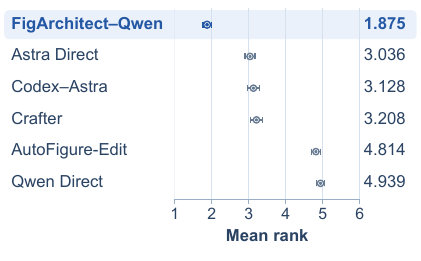}
\captionof{figure}{\textbf{Human ranking.} Mean ranks and 95\% task-bootstrap intervals.}
\label{fig:human_ranking}
\end{minipage}\hfill
\begin{minipage}[t]{0.54\linewidth}
\vspace{0pt}
\linespread{1}\selectfont
Three blinded reviewers ranked six methods on 120 tasks. \textbf{FigArchitect ranks first on average at 1.875}, followed by Astra Direct at 3.036 (Figure~\ref{fig:human_ranking}). It ranks first in \textbf{47.8\%} of judgments and in the top two in \textbf{76.9\%}, with mean ranks of 1.617 on CraftBench and 1.927 on FigureBench.

FigArchitect has the best mean rank for each reviewer and retains that lead when the rankings from any one reviewer are omitted. Across the five baselines, it is preferred in 72.2\%--97.2\% of same-task judgments, including 75.0\% against Codex--Astra and 74.7\% against Astra Direct.
\end{minipage}\par

By majority vote across the three reviewers, FigArchitect wins on 98 of 120 tasks against Codex--Astra and on 100 of 120 tasks against both Astra Direct and Crafter. The supplement reports ranking distributions, pairwise preferences, and agreement among reviewers.

%% file: tables/tab1_main.tex
\begin{table}[!t]
\centering
\footnotesize
\setlength{\tabcolsep}{2.4pt}
\renewcommand{\arraystretch}{0.96}
\setlength{\aboverulesep}{1.5pt}
\setlength{\belowrulesep}{1.5pt}
\captionsetup{skip=4pt}
\caption{\textbf{Benchmark results.} CraftBench uses 59 tasks. \textsuperscript{\dag} marks the shared 100 FigureBench tasks; other FigureBench rows use 300 tasks.}
\label{tab:main_results}
\begin{tabularx}{\linewidth}{lccc>{\centering\arraybackslash}Xccc>{\centering\arraybackslash}X}
\toprule
\multirow{2}{*}{\textbf{Method}} & \multicolumn{4}{c}{\textbf{CraftBench} $\uparrow$} & \multicolumn{4}{c}{\textbf{FigureBench} $\uparrow$} \\
\cmidrule(lr){2-5}\cmidrule(l){6-9}
 & Faithfulness & Readability & Acad. Format & \textbf{Overall} & Accuracy & Completeness & Clarity & \textbf{Overall} \\
\midrule
\multicolumn{9}{c}{\itshape Direct model generation} \\
Qwen Direct SVG~\cite{qwen38flash2026} & 6.741 & 5.948 & 6.138 & 6.415 & 7.829 & 7.991 & 7.281 & 7.419 \\
GPT-6 Astra Direct~\cite{gpt6astra2026} & 6.881 & 6.678 & 6.797 & 6.810 & 8.095 & 8.097 & 7.947 & 8.007 \\
\midrule
\multicolumn{9}{c}{\itshape General-purpose agent harness} \\
Codex--Astra~\cite{codex2025,gpt6astra2026} & 6.864 & 6.610 & 6.661 & 6.758 & 7.999 & 7.957 & 7.907 & 7.960 \\
\midrule
\multicolumn{9}{c}{\itshape Specialized figure workflows} \\
AutoFigure-Edit~\cite{autofigure-edit2026} & 5.254 & 5.288 & 4.034 & 5.042 & 5.245 & 6.021 & 5.222 & 5.328 \\
Crafter~\cite{crafter2026}\textsuperscript{\dag} & 6.390 & 6.492 & 6.492 & 6.436 & 6.590 & 7.091 & 6.932 & 7.084 \\
FigTree (one round)~\cite{figtree2026}\textsuperscript{\dag} & 5.254 & 6.051 & 5.797 & 5.570 & 5.404 & 4.752 & 6.563 & 5.811 \\
\rowcolor{mainResultHighlight}[2.7pt][2.7pt]
\textbf{FigArchitect--Qwen} & \textbf{7.271} & \textbf{6.915} & \textbf{7.237} & \textbf{7.168} & \textbf{8.658} & \textbf{8.693} & \textbf{8.348} & \textbf{8.468} \\
\bottomrule
\end{tabularx}
\end{table}

%% file: tables/tab2_controller.tex
\centering
\footnotesize
\setlength{\tabcolsep}{2.2pt}
\caption{\textbf{Controller transfer on 120 shared tasks.} Green values show score gains over direct generation with the same controller.}
\label{tab:controller_transfer}
\begin{tabularx}{\linewidth}{l*{4}{>{\centering\arraybackslash}X}}
\toprule
 & \multicolumn{2}{c}{\textbf{CraftBench} $\uparrow$} & \multicolumn{2}{c}{\textbf{FigureBench} $\uparrow$} \\
\cmidrule(lr){2-3} \cmidrule(lr){4-5}
\textbf{Controller} & Direct & Ours & Direct & Ours \\
\midrule
Qwen~\cite{qwen38flash2026} & 6.582 & \cellcolor{mainResultHighlight}\textbf{7.314}\,{\scriptsize\color{mainResultGain}$+0.732$} & 7.526 & \cellcolor{mainResultHighlight}\textbf{8.550}\,{\scriptsize\color{mainResultGain}$+1.024$} \\
DeepSeek~\cite{deepseek41flash2026} & 6.818 & \cellcolor{mainResultHighlight}\textbf{7.091}\,{\scriptsize\color{mainResultGain}$+0.273$} & 8.078 & \cellcolor{mainResultHighlight}\textbf{8.466}\,{\scriptsize\color{mainResultGain}$+0.388$} \\
\bottomrule
\end{tabularx}

%% file: tables/tab4_supplementary.tex
\centering
\footnotesize
\setlength{\tabcolsep}{2.2pt}
\renewcommand{\arraystretch}{1.17}
\caption{\textbf{Publication form and readability.} Counts show outputs with evident or critical constraints on the 120 shared tasks.}
\label{tab:supplementary}
\begin{tabularx}{\linewidth}{l*{3}{>{\centering\arraybackslash}X}}
\toprule
\textbf{Method} & \textbf{Publication Form} $\downarrow$ & \textbf{Readability Issues} $\downarrow$ & \textbf{Either Type} $\downarrow$ \\
\midrule
Codex--Astra & 67/120 & 8/120 & 70/120 \\
\rowcolor{mainResultHighlight}[2.5pt][2.5pt]
FigArchitect--Qwen & \textbf{19/120} & \textbf{2/120} & \textbf{20/120} \\
\bottomrule
\end{tabularx}

%% file: tables/tab3_ablation.tex
\centering
\footnotesize
\setlength{\tabcolsep}{2.2pt}
\captionof{table}{\textbf{Construction ablations.} The full harness and three variants are evaluated on the same 120 tasks.}
\label{tab:ablation}
\begin{tabularx}{\linewidth}{l*{2}{>{\centering\arraybackslash}X}}
\toprule
\textbf{Configuration} & \textbf{CraftBench} $\uparrow$ & \textbf{FigureBench} $\uparrow$ \\
\midrule
\rowcolor{mainResultHighlight}[2.5pt][2.5pt]
Full & \textbf{7.314} & \textbf{8.550} \\
Flat Contract & 7.100 & 8.181 \\
Native-only Tools & 6.895 & 8.437 \\
w/o Critic Details & 7.041 & 8.443 \\
\bottomrule
\end{tabularx}

%% file: tables/tab5_afed_qwen.tex
\centering
\footnotesize
\setlength{\tabcolsep}{2.2pt}
\captionof{table}{\textbf{Same-controller comparison.} Overall scores for two editable figure construction workflows.}
\label{tab:afed_qwen}
\begin{tabularx}{\linewidth}{l*{2}{>{\centering\arraybackslash}X}}
\toprule
\textbf{Method} & \textbf{CraftBench} $\uparrow$ & \textbf{FigureBench} $\uparrow$ \\
\midrule
AutoFigure-Edit--Qwen & 5.464 & 7.727 \\
\rowcolor{mainResultHighlight}[2.5pt][2.5pt]
FigArchitect--Qwen & \textbf{7.314} & \textbf{8.550} \\
\midrule
Ours $-$ AFE-Q & +1.850 & +0.823 \\
\bottomrule
\end{tabularx}

%% file: sec/6_conclusion.tex
\section{Conclusion}

We presented FigArchitect, a harness that turns scientific figure construction into state-dependent tool use over native editable objects. A unified multimodal policy links scientific content through a hierarchical contract, chooses heterogeneous construction tools, and revises the figure against localized render feedback, without whole-image generation or reconstruction. On CraftBench and FigureBench, FigArchitect--Qwen scores \textbf{6.1\% and 6.4\% higher} than Codex--Astra, respectively, with approximately \textbf{93\% lower estimated model API cost}.

On the shared 120-task subset, evident publication-form or readability constraints fall from \textbf{70 outputs to 20}, and three reviewers give FigArchitect the best mean rank of \textbf{1.875} among six systems. Gains with both Qwen and DeepSeek and the ablation results support the value of the construction organization. These findings show that low-cost multimodal models can produce high-quality scientific figures by selecting tools, maintaining editable state, and correcting their work against rendered evidence.

\paragraph{Limitations.}
FigArchitect focuses on native vector diagrams and structured charts while capping generated local icons at two per figure, so intricate photorealistic or freeform artistic illustrations remain outside its primary scope. In addition, our automatic benchmark and constraint metrics rely on a vision-language judge, which we complement with a blinded human ranking study across 120 tasks. Finally, closed-loop construction requires multiple model calls and therefore incurs higher latency and token usage than single-pass SVG generation, even though its estimated API cost remains far below that of general-purpose coding agents.

%% file: appendix/supplementary.tex
\appendix
\setcounter{figure}{0}
\setcounter{table}{0}
\renewcommand{\thesection}{S\arabic{section}}
\renewcommand{\thetable}{S\arabic{table}}
\renewcommand{\thefigure}{S\arabic{figure}}
\renewcommand{\theHtable}{supp.\arabic{table}}
\renewcommand{\theHfigure}{supp.\arabic{figure}}

\phantomsection
\section*{Supplementary Material}
\addcontentsline{toc}{section}{Supplementary Material}
\input{appendix/methods}
\FloatBarrier
\input{appendix/evaluation}

\FloatBarrier
\input{appendix/quantitative}

\FloatBarrier
\input{appendix/human}
\FloatBarrier
\input{appendix/examples}

\section{Prompts}
\label{supp:prompts}
\input{appendix/harness_prompts}
\input{appendix/eval_prompts}
\input{appendix/baseline_prompts}

%% file: appendix/methods.tex
\section{FigArchitect: Harness Details}
\label{sup:harness}

\subsection{State and Tool Interfaces}

Each successful scene write increments the revision and invalidates the previous render and diagnostics. Several placements may reference the same local asset, with each placement retaining its own role and geometry.

\begin{center}
\small
\begin{tabular}{@{}>{\raggedright\arraybackslash}p{0.29\linewidth}p{0.66\linewidth}@{}}
\toprule
\textbf{Interface} & \textbf{Inputs and effects} \\
\midrule
\texttt{save\_contract} & Validates and stores the complete contract before scene construction. \\
\texttt{write\_scene} & Commits the scene with its asset references. Incomplete drafts can be retained for corrections or asset binding. \\
\texttt{plot\_chart} & Takes data and a declared chart slot. Returns native axes, text, and marks for a later scene write. \\
\texttt{resolve\_visual\_slots} & Checks asset identities and returns the paths to available images for declared slots. \\
\texttt{inspect\_scene}, \texttt{read\_repair\_context} & Return scene fields, diagnostics, and allowed target IDs. Long reports can be read in pages. \\
\texttt{patch\_scene}, \texttt{rebuild\_components} & Update named objects or rebuild named components while protecting unrelated components and their connections. \\
\texttt{replace\_region\_assembly} & Replaces the contract and scene assembly of a named parent region. \\
\bottomrule
\end{tabular}
\end{center}

The chart tool supports line, scatter, and bar charts. For quantitative charts, it checks that the cited passage appears verbatim in the task and that every series coordinate occurs as a numeric token in that passage. The full harness allows up to two distinct generated icons per figure. Qwen-Image-2.1~\cite{qwenimage21_2026} generates them after the runtime validates the declared slot and native draft.

\subsection{Validation, Feedback, and Candidate Selection}

Scene validation checks ID uniqueness, correspondence between contract and scene regions and components, element ownership, native geometry, connector endpoints, and asset bindings. It also verifies that each chart slot uses the native elements returned by the plotting tool.

The full harness starts with a limit of 24 controller turns and can extend it to 32 while construction is progressing. The cost warning threshold is 48 API calls. Each trajectory allows up to three critic passes. A second repair is allowed if the first raised the critic score by at least three points, a contract-level defect remains, or a hard error persists. The runtime stops early at a score of 90 or higher if only minor scene issues remain and there are no hard errors or contract-level defects.

Before export, the runtime checks that the selected candidate's artifacts match its reviewed revision. If two eligible candidates have the same internal critic score, the later revision takes precedence.

%% file: appendix/evaluation.tex
\section{Experimental Setup}
\label{supp:eval}

\subsection{Benchmark Scoring}
The main comparison uses 59 text-to-image academic tasks from CraftBench~\cite{crafter2026} and up to 300 tasks from FigureBench~\cite{autofigure2026}. The controlled comparisons use a shared subset of 20 CraftBench and 100 FigureBench tasks. Crafter and FigTree use this same 100-task FigureBench subset, comprising 70 paper, 12 survey, 12 textbook, and 6 blog tasks. For both benchmarks, Gemini 3.8 Flash~\cite{gemini38flash2026} scores one delivered raster image per request, with temperature 0 and a 5,000-token output budget. We compute totals from the returned criterion scores.

\paragraph{CraftBench.}
The request supplies the target caption, available paper context and illustrator's brief, and the delivered candidate. The judge scores content faithfulness $F$, readability $R$, and academic format $A$ on a 0--10 scale. Using the published weights~\cite{crafter2026}, we compute $(3F + 1.5R + A)/5.5$ for each figure, then average the recorded totals. Crafter's original benchmark also reports a separate comparison against human figures.

\paragraph{FigureBench.}
The request supplies the source text and attaches the benchmark reference image followed by the delivered candidate. The judge scores each of the eight published dimensions~\cite{autofigure2026} on a 0--10 scale: aesthetic quality, visual expressiveness, professional polish, clarity, logical flow, accuracy, completeness, and appropriateness. Overall is their arithmetic mean, rounded to three decimals per figure before aggregation.

\subsection{Publication Form and Readability}
On the shared subset, Gemini 3.8 Flash receives a separate diagnostic request at temperature 0 with an 8,192-token output budget. The request includes the supporting text, followed by the benchmark reference, the unmodified candidate, and its standardized preview. The preview centers the full candidate on a $1063\times1004$-pixel white canvas, preserving its aspect ratio and margins. Both severity ratings use this preview, and box coordinates $[x_0,y_0,x_1,y_1]$ are normalized to its canvas.

For each visible issue, the judge records its primary category, an issue ID, a reason, and a normalized bounding box. Table~\ref{supp:tab:severity-rubric} gives the severity criteria. In main-paper Table~\ref{tab:supplementary}, \emph{Either} counts each output once if at least one severity rating reaches 2. The table uses the two severity fields from the diagnostic request, which also asks for five auxiliary quality scores.

\begin{table}[!ht]
\centering
\small
\caption{Severity rubric for the two supplemental diagnoses. Each nonzero severity requires a reason and localized evidence.}
\label{supp:tab:severity-rubric}
\begin{tabular}{@{}c p{0.435\textwidth} p{0.435\textwidth}@{}}
\toprule
Level & Publication form & Readability \\
\midrule
0 & Composition is suited to embedding in scientific text. Concise titles, necessary panels and meaningful icons are acceptable. & The core labels, paths, and relationships are clear. \\
\addlinespace[5pt]
1 & Minor presentation treatment is visible, while the figure remains focused on the mechanism. & Local text is small or crowded, while the main explanation remains easy to follow. \\
\addlinespace[5pt]
2 & A prominent presentation header combines with slide-like sections or substantial explanatory prose and materially affects the composition. & Some core labels or connections need substantial effort or magnification, while most of the explanation remains recoverable. \\
\addlinespace[5pt]
3 & Presentation conventions dominate the figure and make it function as a standalone lecture or presentation page. Irrelevant decorative material can also dominate. & Serious overlaps, clipping, or illegibility of core labels substantially obstruct the main explanation. \\
\bottomrule
\end{tabular}
\end{table}

%% file: appendix/quantitative.tex
\section{Additional Quantitative Results}
\label{sec:supp-quantitative}

Tables~\ref{tab:supp-craft} and~\ref{tab:supp-figurebench} break down the results in Table~\ref{tab:main_results} by scoring dimension.

\subsection{Benchmark Scores by Dimension and Source}
All methods are evaluated on the 59 CraftBench tasks. Crafter and FigTree use the same 100 FigureBench tasks, and the remaining methods use 300. Overall is computed per figure and averaged over scored outputs.

\begin{table}[!htbp]
\centering\small
\caption{Full CraftBench scores for the academic text-to-image tasks in the main comparison.}
\label{tab:supp-craft}
\begin{tabular*}{\linewidth}{@{\extracolsep{\fill}}lrrrrr@{}}
\toprule
Method & Assigned tasks & Faithfulness & Readability & Academic format & Overall $\uparrow$ \\
\midrule
Qwen Direct SVG~\cite{qwen38flash2026} & 59 & 6.741 & 5.948 & 6.138 & 6.415 \\
GPT-6 Astra Direct~\cite{gpt6astra2026} & 59 & 6.881 & 6.678 & 6.797 & 6.810 \\
Codex--Astra~\cite{codex2025,gpt6astra2026} & 59 & 6.864 & 6.610 & 6.661 & 6.758 \\
AutoFigure-Edit~\cite{autofigure-edit2026} & 59 & 5.254 & 5.288 & 4.034 & 5.042 \\
Crafter~\cite{crafter2026} & 59 & 6.390 & 6.492 & 6.492 & 6.436 \\
FigTree (one round)~\cite{figtree2026} & 59 & 5.254 & 6.051 & 5.797 & 5.570 \\
\textbf{FigArchitect--Qwen} & 59 & \textbf{7.271} & \textbf{6.915} & \textbf{7.237} & \textbf{7.168} \\
\bottomrule
\end{tabular*}
\end{table}

\begin{table}[!htbp]
\centering\small
\caption{FigureBench scores by dimension. Aes., Expr., and Polish denote aesthetic quality, visual expressiveness, and professional polish. Flow denotes logical flow. Acc., Comp., and Appr. denote accuracy, completeness, and appropriateness.}
\label{tab:supp-figurebench}
\setlength{\tabcolsep}{2.5pt}
\begin{tabular*}{\linewidth}{@{\extracolsep{\fill}}lrrrrrrrrrr@{}}
\toprule
Method & Assigned tasks & Aes. & Expr. & Polish & Clarity & Flow & Acc. & Comp. & Appr. & Overall $\uparrow$ \\
\midrule
Qwen Direct SVG~\cite{qwen38flash2026} & 300 & 7.361 & 7.361 & 6.983 & 7.281 & 7.428 & 7.829 & 7.991 & 7.120 & 7.419 \\
GPT-6 Astra Direct~\cite{gpt6astra2026} & 300 & 8.087 & 7.879 & 7.697 & 7.947 & 8.201 & 8.095 & 8.097 & 8.050 & 8.007 \\
Codex--Astra~\cite{codex2025,gpt6astra2026} & 300 & 8.091 & 7.846 & 7.720 & 7.907 & 8.148 & 7.999 & 7.957 & 8.014 & 7.960 \\
AutoFigure-Edit~\cite{autofigure-edit2026} & 300 & 5.577 & 5.665 & 4.325 & 5.222 & 5.813 & 5.245 & 6.021 & 4.753 & 5.328 \\
Crafter~\cite{crafter2026} & 100 & 7.567 & 7.393 & 7.094 & 6.932 & 7.089 & 6.590 & 7.091 & 6.914 & 7.084 \\
FigTree (one round)~\cite{figtree2026} & 100 & 6.707 & 5.197 & 6.138 & 6.563 & 6.490 & 5.404 & 4.752 & 5.239 & 5.811 \\
\textbf{FigArchitect--Qwen} & 300 & \textbf{8.439} & \textbf{8.392} & \textbf{8.438} & \textbf{8.348} & \textbf{8.436} & \textbf{8.658} & \textbf{8.693} & \textbf{8.339} & \textbf{8.468} \\
\bottomrule
\end{tabular*}
\end{table}

In the matched comparison in Table~\ref{tab:supp-source-quality}, paper tasks show the largest score gap. They account for 36 of the 48 fewer publication-form flags in Table~\ref{tab:supp-source-constraints}. FigArchitect--Qwen has one readability flag across six blog tasks.

\begin{table}[!htbp]
\centering\small
\caption{Overall scores by source on the full benchmark suites.}
\label{tab:supp-source-quality}
\begin{tabular*}{\linewidth}{@{\extracolsep{\fill}}lrrr@{}}
\toprule
Source & Tasks & Codex--Astra & FigArchitect--Qwen \\
\midrule
CraftBench academic & 59 & 6.758 & 7.168 \\
FigureBench paper & 200 & 8.399 & 9.030 \\
FigureBench survey & 40 & 7.130 & 7.474 \\
FigureBench textbook & 40 & 6.839 & 7.106 \\
FigureBench blog & 20 & 7.478 & 7.556 \\
\bottomrule
\end{tabular*}
\end{table}

\begin{table}[!htbp]
\centering\small
\caption{Constraint counts by source on the 120-task subset. Counts include outputs with severity $\geq 2$. An output enters the Either count once if it has one or both constraints.}
\label{tab:supp-source-constraints}
\begin{tabular*}{\linewidth}{@{\extracolsep{\fill}}lrrrrrrr@{}}
\toprule
& & \multicolumn{2}{c}{Publication form $\downarrow$} & \multicolumn{2}{c}{Readability $\downarrow$} & \multicolumn{2}{c}{Either $\downarrow$} \\
\cmidrule(lr){3-4}\cmidrule(lr){5-6}\cmidrule(l){7-8}
Source & Tasks & Codex & Ours & Codex & Ours & Codex & Ours \\
\midrule
CraftBench academic & 20 & 0 & 0 & 0 & 0 & 0 & 0 \\
FigureBench paper & 70 & 50 & 14 & 6 & 1 & 53 & 15 \\
FigureBench survey & 12 & 4 & 1 & 1 & 0 & 4 & 1 \\
FigureBench textbook & 12 & 9 & 2 & 1 & 0 & 9 & 2 \\
FigureBench blog & 6 & 4 & 2 & 0 & 1 & 4 & 2 \\
\midrule
Total & 120 & 67 & 19 & 8 & 2 & 70 & 20 \\
\bottomrule
\end{tabular*}
\end{table}

\subsection{API Cost and Uncertainty}
Figure~\ref{fig:cost_quality} uses one per-figure cost estimate per method across both panels. On the shared 120 tasks, complete usage records cover 105 FigArchitect--Qwen, 115 FigArchitect--DeepSeek, 116 Qwen Direct SVG, and 120 tasks each for GPT-6 Astra Direct and Codex--Astra. AutoFigure-Edit and Crafter use their configuration estimates at 7 CNY per USD. Quality scores in Figure~\ref{fig:cost_quality} cover the shared 20 CraftBench and 100 FigureBench tasks. Costs apply separate rates to uncached input, cached input, and billable output, and exclude external evaluation.

\begin{table}[!htbp]
\centering\small
\caption{Mean generation resources per delivered figure. Entries in Assigned tasks give the evaluation cohort size. Means use available usage records or reported configuration summaries. Tokens are in thousands, and Input includes Cached input.}
\label{tab:supp-resources}
\begin{tabular*}{\linewidth}{@{\extracolsep{\fill}}lrrrrrr@{}}
\toprule
Method & Assigned tasks & Input & Output & Cached input & Calls & USD/figure \\
\midrule
FigArchitect--Qwen & 359 & 573.17 & 177.62 & 357.97 & 16.26 & 0.1215 \\
FigArchitect--DeepSeek & 120 & 651.61 & 172.04 & 437.37 & 19.86 & 0.2733 \\
GPT-6 Astra Direct & 359 & 8.42 & 7.19 & 0.09 & 1.00 & 0.4430 \\
Codex--Astra & 359 & 562.04 & 13.59 & 494.17 & 15.11 & 1.8522 \\
Qwen Direct SVG & 359 & 8.65 & 10.01 & 0.00 & 1.00 & 0.0060 \\
AutoFigure-Edit & 359 & 15.00 & 35.22 & 0.00 & 2.42 & 0.4988 \\
Crafter~\cite{crafter2026} & 159 & 153.67 & 94.41 & 0.21 & 47.42 & 2.9449 \\
\bottomrule
\end{tabular*}
\end{table}

On the 329 tasks with complete delivered-workflow records for both FigArchitect--Qwen and Codex--Astra, the respective costs are \$0.1215 and \$1.8544 per figure. Counting all recorded generation attempts, including additional trajectories, their costs are \$0.2126 and \$1.9551 per figure on the 223 tasks with complete records for both methods under this scope.

Figure~\ref{fig:cost_quality} shows marginal 95\% percentile intervals~\cite{efron1994}. Where task-level data are available, we resample tasks with replacement within each benchmark, using 10,000 draws for quality and 20,000 for cost with seed 20261114. Pooled costs hold the observed benchmark proportions fixed. The intervals describe task variability under the selected outputs and cost accounting. Specialist costs are point estimates from configuration summaries.

\subsection{FigTree Pilot and One-Round Configuration}
\label{supp:figtree-budget}

Our pilot used the released FigTree workflow~\cite{figtree2026} with a depth cap of three and up to three repairs per node. Initial and resumed runs used Sonnet~4.6 and Sonnet~5. Eight of the 12 attempted tasks yielded scored outputs. The \$68.15 covers 413 of 426 generation calls, including retries. Four successful batch invocations took 22--115 minutes. The other scored outputs came from earlier runs or a separate recovery.

The one-round configuration allows at most one revision round. The initial batch used Gemini 3.1 Pro Preview, Gemini 3.6 Flash, Gemini 3.8 Flash, and Claude Sonnet~5 with tighter output limits. Its 20 CraftBench and 100 FigureBench outputs supply the shared cost--quality comparison. Table~\ref{tab:main_results} uses a subsequent full run of 59 CraftBench tasks with the one-round setting and the initial 100 FigureBench outputs. The eight pilot pairs compare configurations with different models and generation limits, using the same Gemini 3.8 Flash scoring rubric.

In the full CraftBench run, two judge requests needed retries with tool calls disabled. One retry also reiterated the required JSON response format. The scoring criteria and weights were identical for all outputs.

\begin{samepage}
The FigTree estimate of \$0.114 per figure in Figure~\ref{fig:cost_quality} uses aggregate generation usage from the original 120-output batch, standard short-context Gemini 3.1 Pro rates, and output tokens treated as including reasoning. The subsequent 59-task CraftBench archive contains SVGs only. If the separately reported reasoning tokens were additional, the estimate would be \$0.129--\$0.164 per figure, depending on model mix.\par
\end{samepage}

\input{tables/tab_supp_figurebench_shared}

%% file: tables/tab_supp_figurebench_shared.tex
\begin{table}[!t]
\centering\small
\caption{\textbf{Quality on the shared 100-task FigureBench subset.}}
\label{tab:supp-figurebench-shared}
\begin{tabular*}{\linewidth}{@{\extracolsep{\fill}}lrrrr@{}}
\toprule
Method & Accuracy & Completeness & Clarity & \textbf{Overall} $\uparrow$ \\
\midrule
Crafter~\cite{crafter2026} & 6.590 & 7.091 & 6.932 & 7.084 \\
FigTree (one round)~\cite{figtree2026} & 5.404 & 4.752 & 6.563 & 5.811 \\
Codex--Astra~\cite{codex2025,gpt6astra2026} & 8.008 & 7.922 & 7.922 & 7.971 \\
FigArchitect--Qwen & \textbf{8.731} & \textbf{8.748} & \textbf{8.447} & \textbf{8.550} \\
\bottomrule
\end{tabular*}
\end{table}

%% file: appendix/human.tex
\section{Human Evaluation Details}
\label{supp:ranking}

\paragraph{Tasks and reviewers.}
Following the blinded protocol in main-paper Section~4, three researchers with doctoral degrees each provided a complete ranking of the six methods for every task by suitability for use in a paper. The 120 tasks yielded 360 task--reviewer rankings. The evaluation proceeded without separate institutional ethics review because it consisted solely of three researchers ranking figures with method names hidden after providing informed consent.

\paragraph{Summaries and uncertainty.}
For main-paper Figure~\ref{fig:human_ranking} and the tables below, we compute 95\% confidence intervals from 20,000 task-level bootstrap draws stratified by benchmark~\cite{efron1994}, with base seed 20261116. Each sampled task retains all six methods and all three reviewers' rankings. The intervals reflect variation across tasks for the fixed outputs and reviewers.

\par\medskip\noindent\begin{minipage}{\linewidth}
\centering\small
\captionof{table}{Human rankings of six methods. Top-1 and Top-2 shares use 360 task--reviewer judgments.}
\label{supp:tab:ranking}
\setlength{\tabcolsep}{7pt}
\begin{tabular}{@{}lccc@{}}
\toprule
Method & Mean rank $\downarrow$ [95\% CI] & Top-1 share & Top-2 share \\
\midrule
\textbf{FigArchitect--Qwen} & \textbf{1.875} [1.767, 1.989] & \textbf{172 / 360, 47.8\%} & \textbf{277 / 360, 76.9\%} \\
Astra Direct & 3.036 [2.903, 3.169] & 43 / 360, 11.9\% & 130 / 360, 36.1\% \\
Codex--Astra & 3.128 [2.975, 3.283] & 47 / 360, 13.1\% & 121 / 360, 33.6\% \\
Crafter & 3.208 [3.042, 3.381] & 79 / 360, 21.9\% & 132 / 360, 36.7\% \\
AutoFigure-Edit & 4.814 [4.689, 4.933] & 18 / 360, 5.0\% & 48 / 360, 13.3\% \\
Qwen Direct & 4.939 [4.828, 5.050] & 1 / 360, 0.3\% & 12 / 360, 3.3\% \\
\bottomrule
\end{tabular}
\end{minipage}\par\medskip

\par\medskip\noindent\begin{minipage}{\linewidth}
\centering\small
\captionof{table}{Mean ranks by benchmark and reviewer. Each benchmark column averages the three reviewers, and each reviewer column averages all 120 tasks.}
\label{supp:tab:ranking-subsets}
\setlength{\tabcolsep}{9pt}
\begin{tabular}{@{}lccccc@{}}
\toprule
Method & CraftBench $\downarrow$ & FigureBench $\downarrow$ & P1 $\downarrow$ & P2 $\downarrow$ & P3 $\downarrow$ \\
\midrule
\textbf{FigArchitect--Qwen} & \textbf{1.617} & \textbf{1.927} & \textbf{1.508} & \textbf{2.358} & \textbf{1.758} \\
Astra Direct & 2.783 & 3.087 & 3.567 & 2.925 & 2.617 \\
Codex--Astra & 3.400 & 3.073 & 3.717 & 3.108 & 2.558 \\
Crafter & 3.517 & 3.147 & 3.358 & 2.408 & 3.858 \\
AutoFigure-Edit & 4.350 & 4.907 & 3.517 & 5.183 & 5.742 \\
Qwen Direct & 5.333 & 4.860 & 5.333 & 5.017 & 4.467 \\
\bottomrule
\end{tabular}
\end{minipage}\par\medskip

\par\medskip\noindent\begin{minipage}{\linewidth}
\centering\small
\captionof{table}{Pairwise preferences for FigArchitect--Qwen across 360 task--reviewer judgments. A task counts toward majority preference if at least two reviewers rank FigArchitect ahead of the comparator.}
\label{supp:tab:pairwise}
\setlength{\tabcolsep}{9pt}
\begin{tabular}{@{}lccc@{}}
\toprule
Comparator & Ours ahead / 360 & Preference \% [95\% CI] & Majority / 120 tasks \\
\midrule
Codex--Astra & 270 & 75.0 [70.0, 79.7] & 98 \\
Astra Direct & 269 & 74.7 [70.0, 79.2] & 100 \\
Crafter & 260 & 72.2 [67.8, 76.4] & 100 \\
AutoFigure-Edit & 336 & 93.3 [90.6, 95.8] & 117 \\
Qwen Direct & 350 & 97.2 [95.6, 98.6] & 120 \\
\bottomrule
\end{tabular}
\end{minipage}\par\medskip

FigArchitect retains the best mean rank when any one reviewer is omitted. Its mean ranks are 2.058, 1.633, and 1.933 after omitting P1, P2, and P3, respectively. Crafter places first more often than Astra Direct, which has the better mean rank. Figure~\ref{supp:fig:rank-distribution} shows the full distributions.

\paragraph{Inter-annotator agreement.}
For each task, we compute Kendall's $\tau_b$~\cite{kendall1938} for each reviewer pair and Kendall's $W$~\cite{kendallsmith1939} for the three rankings. The averages in Table~\ref{supp:tab:agreement} show partial agreement and variation in reviewer preferences.

\par\medskip\noindent\begin{minipage}{\linewidth}
\centering\small
\captionof{table}{Taskwise reviewer agreement, averaged over 120 tasks.}
\label{supp:tab:agreement}
\setlength{\tabcolsep}{5pt}
\begin{tabular}{@{}lcc@{}}
\toprule
Comparison & Coefficient & 95\% CI \\
\midrule
P1--P2 ($\tau_b$) & 0.272 & [0.209, 0.336] \\
P1--P3 ($\tau_b$) & 0.267 & [0.211, 0.322] \\
P2--P3 ($\tau_b$) & 0.401 & [0.356, 0.446] \\
Three-reviewer $W$ & 0.595 & [0.565, 0.626] \\
\bottomrule
\end{tabular}
\end{minipage}\par\medskip

\par\medskip\noindent\begin{minipage}{\linewidth}
\centering
\includegraphics[width=0.93\linewidth]{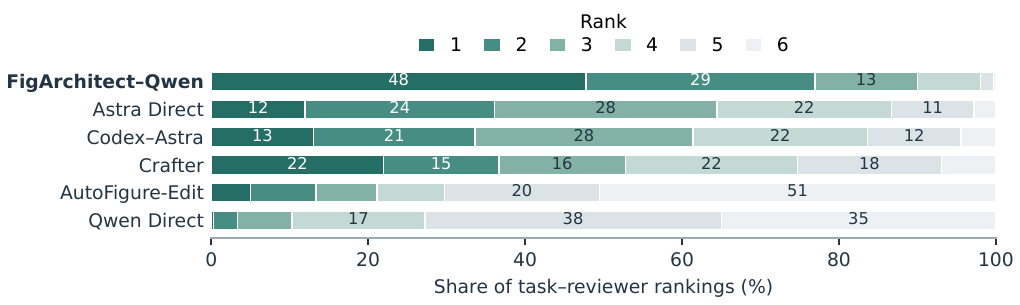}
\captionof{figure}{Rank distributions across 360 task--reviewer judgments per method. Segments show the share assigned each rank from 1 to 6.}
\label{supp:fig:rank-distribution}
\end{minipage}\par\medskip

%% file: appendix/examples.tex
\section{Qualitative Results}
\label{supp:qualitative}

\newcommand{\MarkedTrajectoryRender}[1]{%
  \begingroup
  \setlength{\unitlength}{0.01\linewidth}%
  \begin{picture}(100,67.14286)
  \put(0,0){\includegraphics[width=\linewidth]{#1}}%
  \color[RGB]{188,34,46}\linethickness{0.75pt}%
  \put(6.14,29.14){\framebox(74.64,3.14){}}%
  \put(41.50,15.57){\framebox(23.64,4.57){}}%
  \end{picture}%
  \endgroup
}

\subsection{Construction Trajectory}
\paragraph{Scene-flow diffusion.}
Figure~\ref{supp:fig:trajectory} shows a repair in the DiffSF~\cite{diffsf2024} example from main-paper Figure~\ref{fig:qualitative}. The critic flagged unclear links from the conditioning panel to the reverse steps and a crowded label in the denoising network. The policy read the repair context and revised the scene with \texttt{patch\_scene}. The internal score rose from 84 to 91 out of 100, and the harness delivered the revised figure.

\par\medskip\noindent\begin{minipage}{\linewidth}
\centering
\begin{minipage}[t]{0.485\linewidth}\centering
\small\textbf{Before the repair}\par\smallskip
\MarkedTrajectoryRender{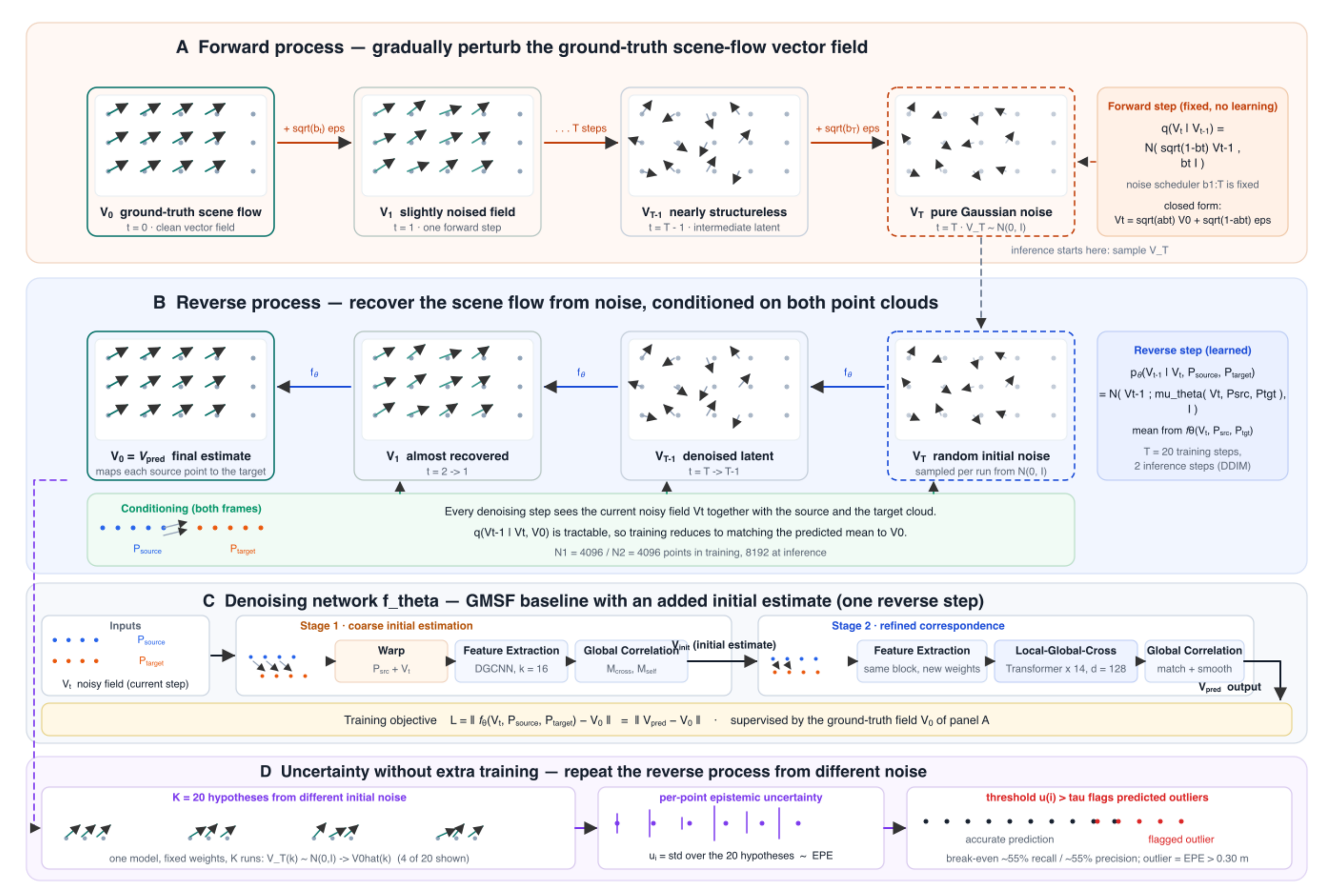}
\end{minipage}\hfill
\begin{minipage}[t]{0.485\linewidth}\centering
\small\textbf{Delivered revision}\par\smallskip
\MarkedTrajectoryRender{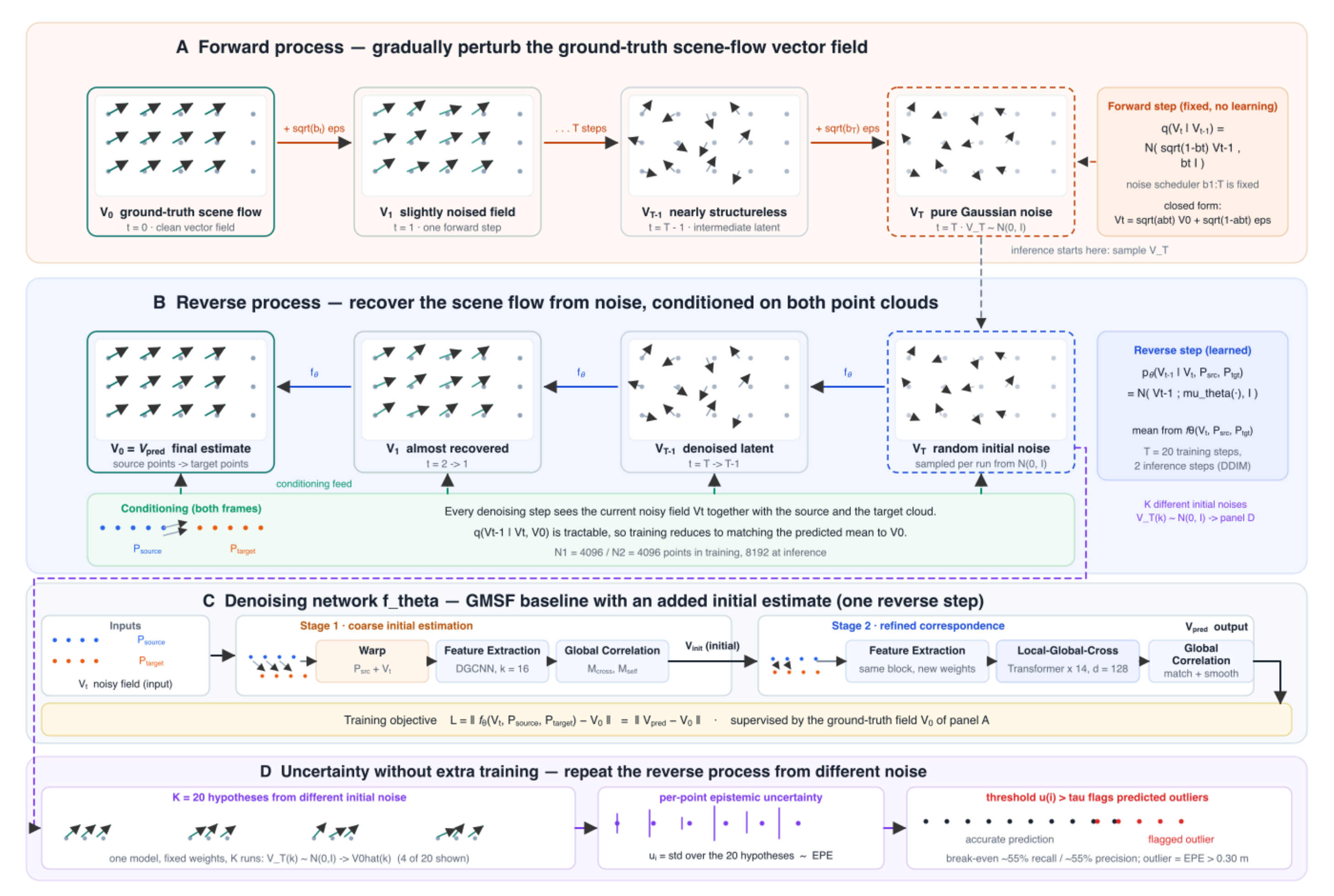}
\end{minipage}
\captionof{figure}{Scene-flow repair within one trajectory. Red boxes mark the added conditioning connections above and the revised stage connector and label below.}
\label{supp:fig:trajectory}
\end{minipage}\par\medskip

\paragraph{Residual readability issues.}
Figure~\ref{supp:fig:failure} shows the two severity-2 readability cases counted for FigArchitect--Qwen in main-paper Table~\ref{tab:supplementary}. At the standard preview size, the blog example's small mathematical annotations and dense text in the bottom cards require magnification, as do the paper example's numerical matrices and subscripts.

\par\medskip\noindent\begin{minipage}{\linewidth}
\centering
\begin{minipage}[t]{0.475\linewidth}\centering
\small\textbf{Blog task}\par\smallskip
\includegraphics[width=\linewidth]{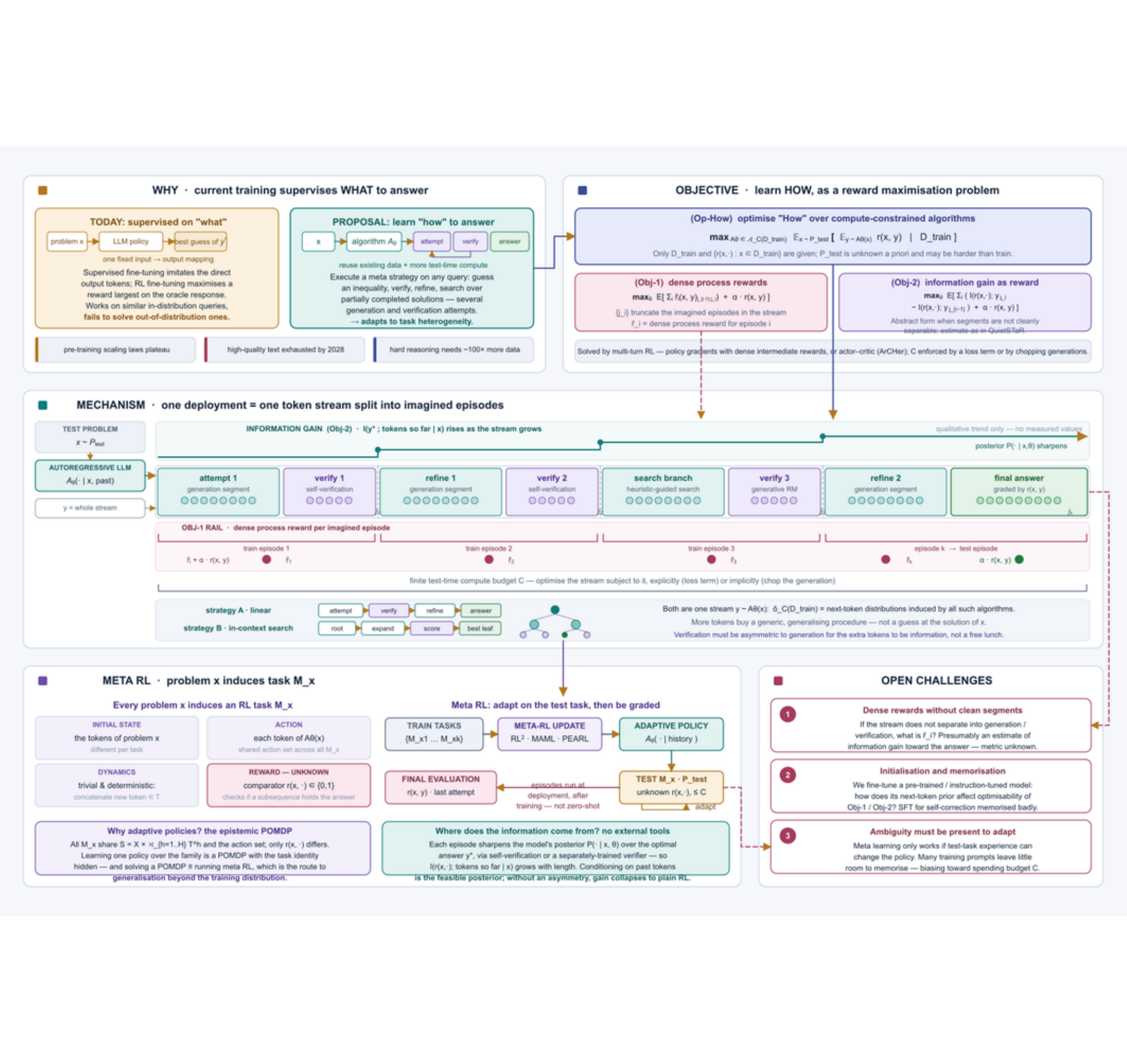}
\end{minipage}\hfill
\begin{minipage}[t]{0.475\linewidth}\centering
\small\textbf{Paper task}\par\smallskip
\includegraphics[width=\linewidth]{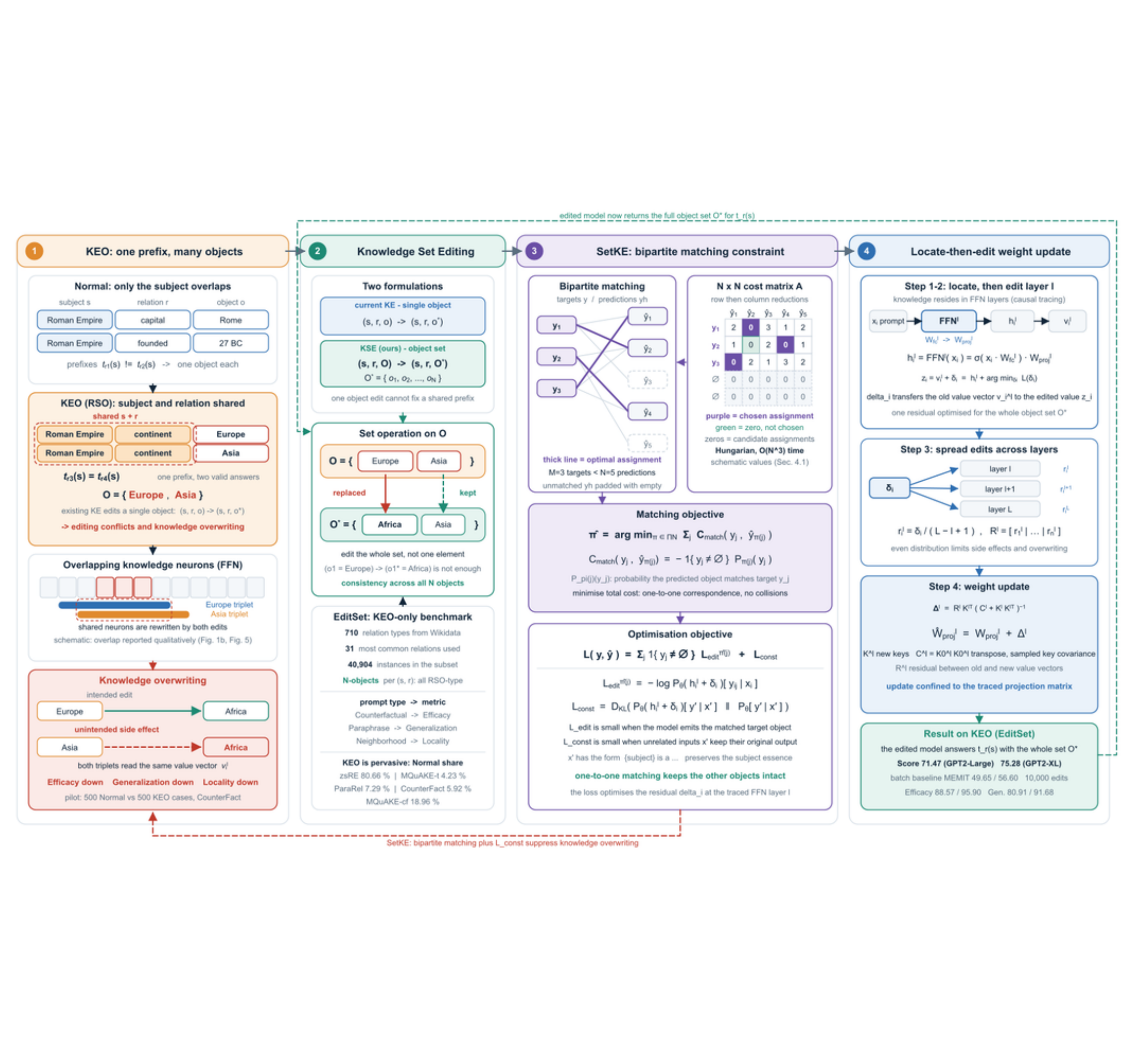}
\end{minipage}
\captionof{figure}{Original evaluation previews of the blog and paper cases with evident readability constraints.}
\label{supp:fig:failure}
\end{minipage}\par\medskip

\subsection{Enlarged Comparisons}
Figures~\ref{supp:fig:large-comparison-first} and~\ref{supp:fig:large-comparison-last} enlarge two examples from main-paper Figure~\ref{fig:qualitative}, with four delivered outputs per task.

\par\smallskip\noindent\begin{minipage}{\linewidth}
\centering
\includegraphics[page=1,width=0.83\linewidth]{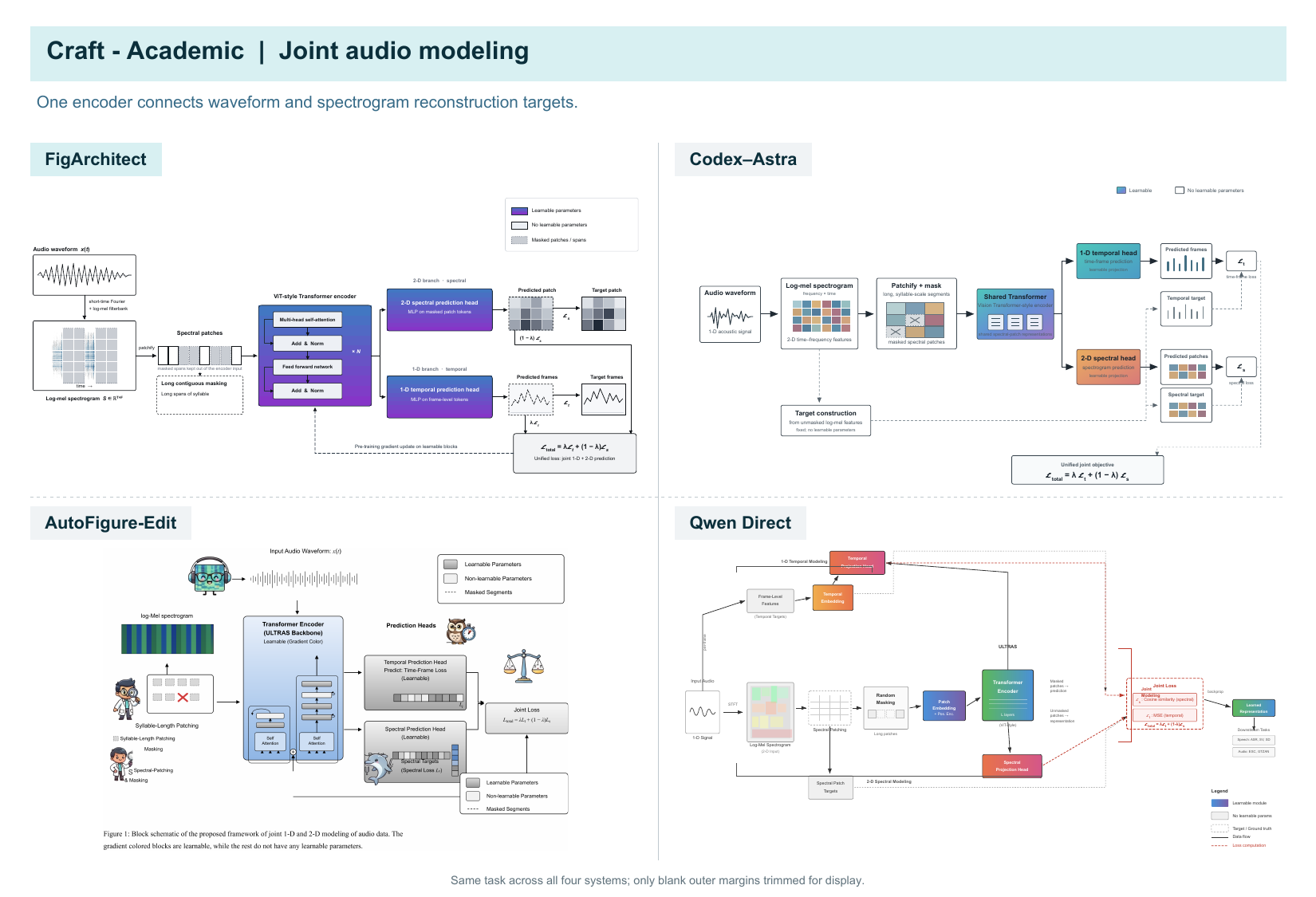}
\captionof{figure}{CraftBench academic task on joint audio modeling.}
\label{supp:fig:large-comparison-first}
\end{minipage}\par\smallskip

\noindent\begin{minipage}{\linewidth}
\centering
\includegraphics[page=2,width=0.83\linewidth]{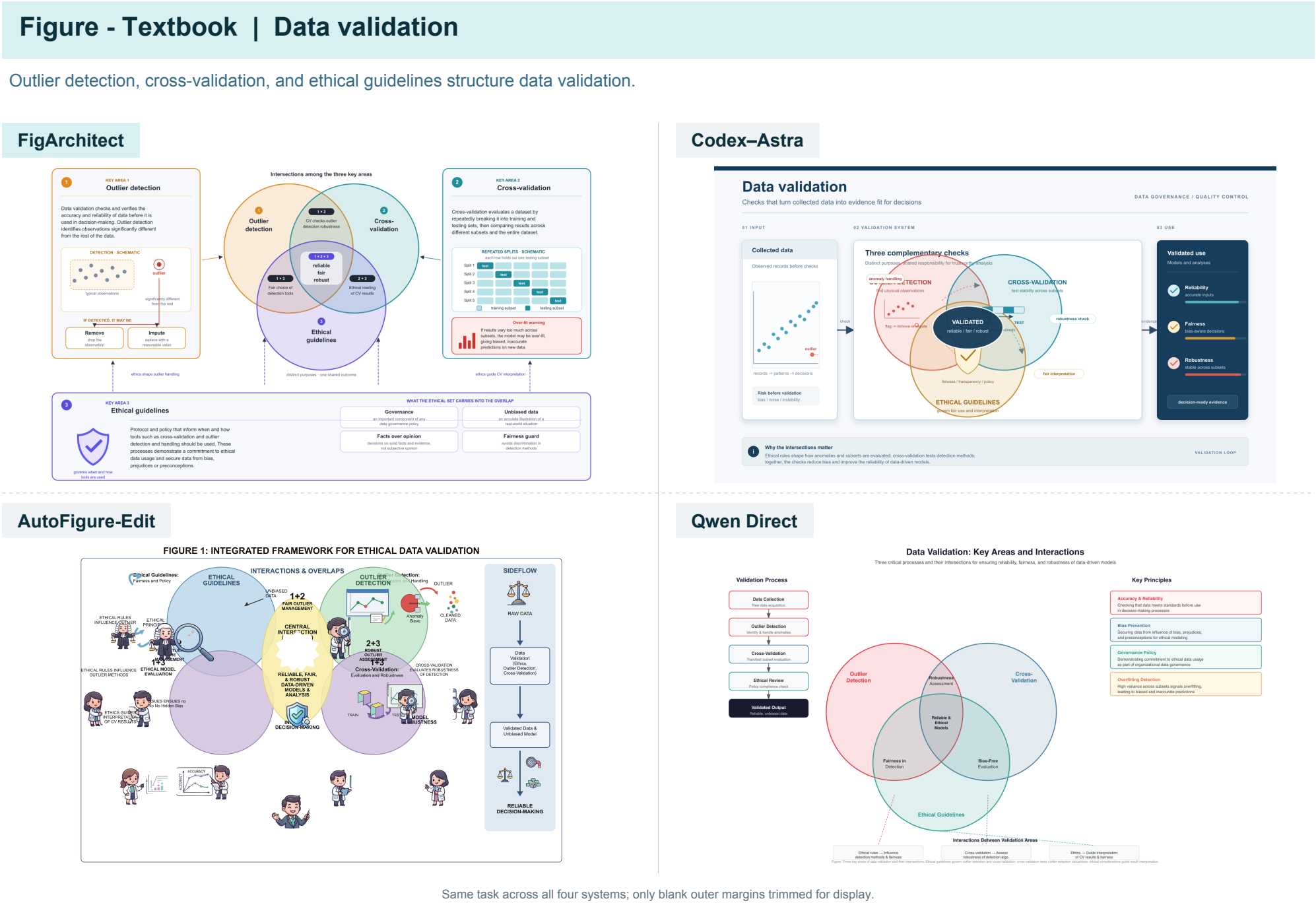}
\captionof{figure}{FigureBench textbook task on data validation.}
\label{supp:fig:large-comparison-last}
\end{minipage}\par\smallskip

\subsection{Additional FigureBench Comparisons}
Figures~\ref{supp:fig:svorf}--\ref{supp:fig:pretraining-corpora} compare FigArchitect--Qwen and Codex--Astra~\cite{codex2025,gpt6astra2026} on four selected FigureBench tasks. Both methods received the same brief for each task.

\newcommand{\CasePanel}[2]{%
  \begin{minipage}[t]{0.486\linewidth}\centering
    \small\textbf{#1}\par\smallskip
    \includegraphics[width=\linewidth]{#2}%
  \end{minipage}%
}

\newcommand{\ComparisonPair}[3]{%
  \par\medskip\noindent\begin{minipage}{\linewidth}
    \centering
    \CasePanel{FigArchitect--Qwen}{appendix/figures/#1_figarchitect.pdf}\hfill
    \CasePanel{Codex--Astra}{appendix/figures/#1_codex_astra.pdf}
    \captionof{figure}{#2}\label{#3}
  \end{minipage}\par
}

\ComparisonPair{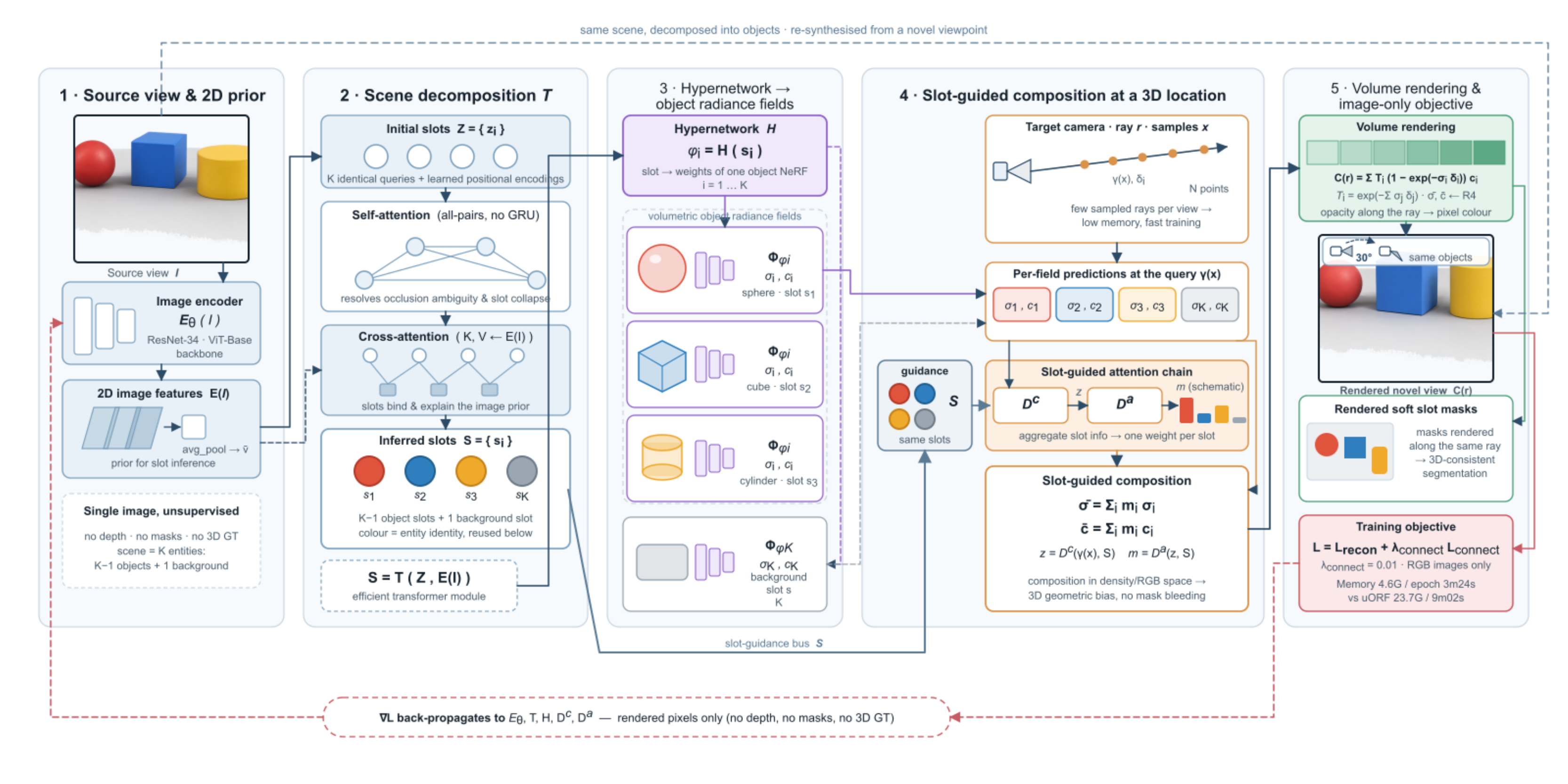}{\textbf{Slot-guided object radiance fields~\cite{qi2023svorf}.} FigArchitect uses consistent shapes and colors to follow individual objects from the source view through their slots and radiance fields to the rendered scene. Codex--Astra summarizes the same stages, with a joint view of the radiance fields.}{supp:fig:svorf}

\addvspace{20pt}
\ComparisonPair{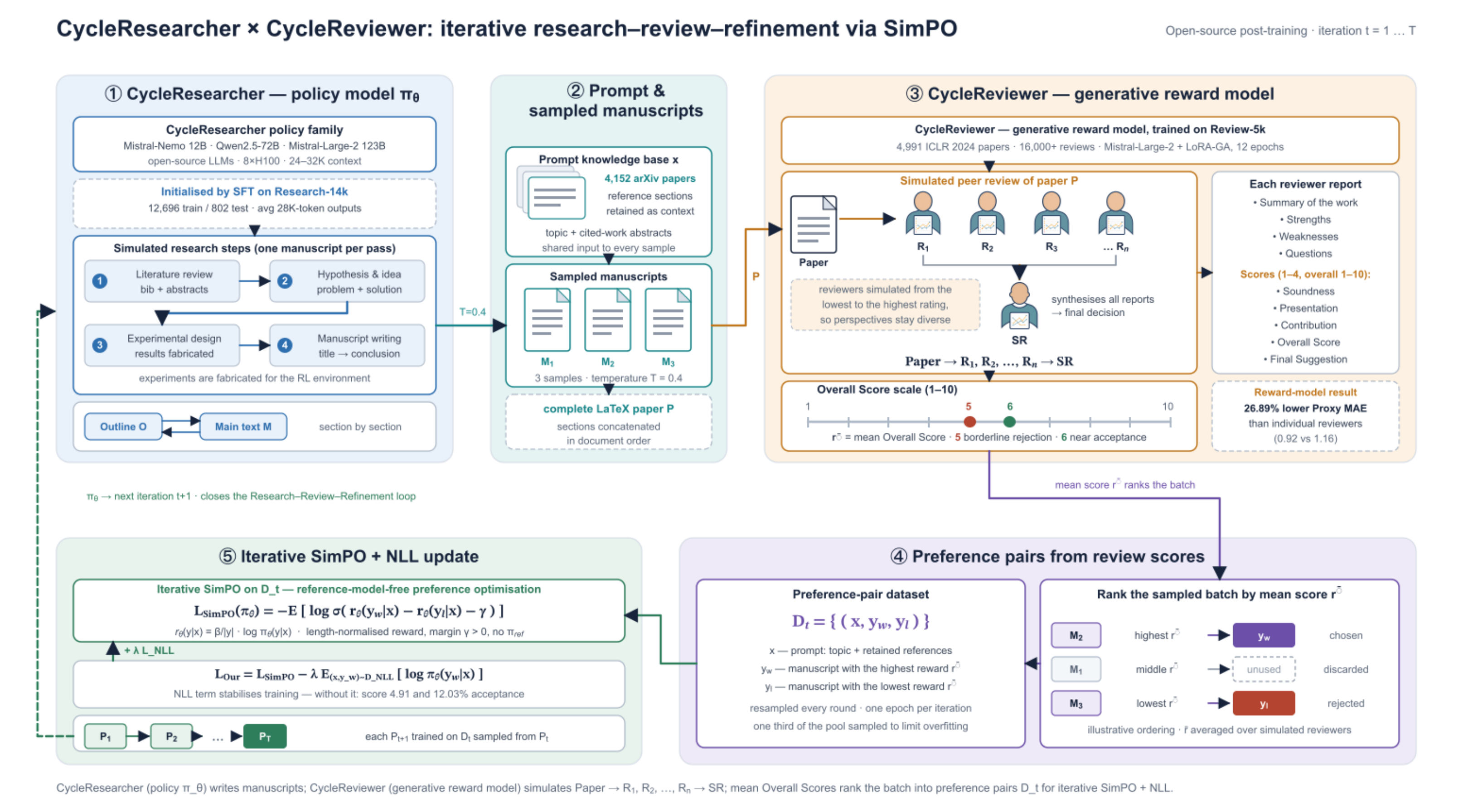}{\textbf{CycleResearcher preference training~\cite{weng2025cycleresearcher}.} FigArchitect traces sampled manuscripts through review, score ranking, preference-pair construction, and the SimPO update. Codex--Astra summarizes the research and review loop at the model level.}{supp:fig:cycle-researcher}

\addvspace{20pt}
\ComparisonPair{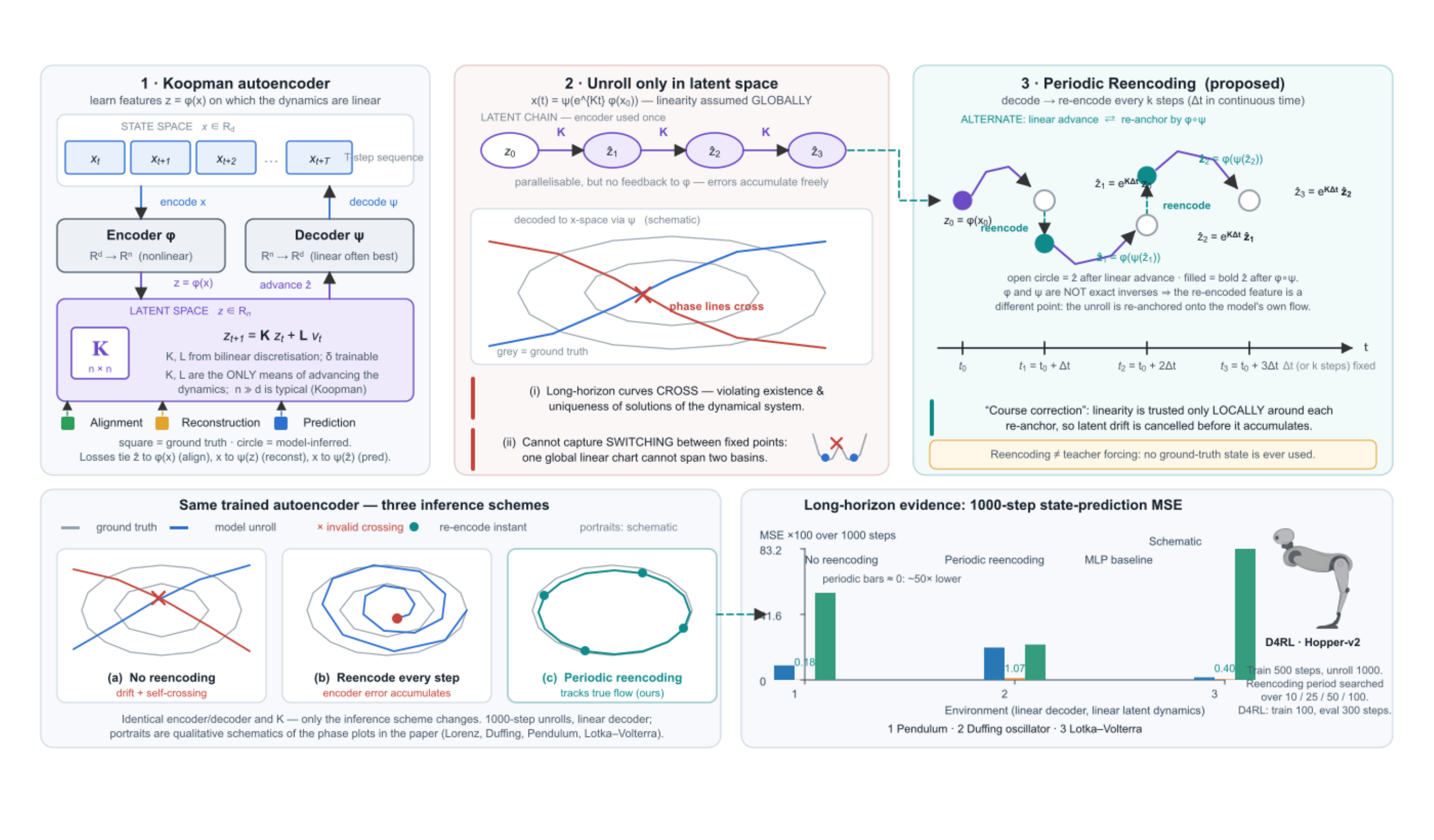}{\textbf{Periodic reencoding for Koopman representations~\cite{fathi2024koopman}.} FigArchitect shows the autoencoder and places the trajectories from three inference schemes side by side. Codex--Astra shows a single reencoding timeline, where missing glyphs obscure parts of the equations.}{supp:fig:koopman-reencoding}

\addvspace{20pt}
\ComparisonPair{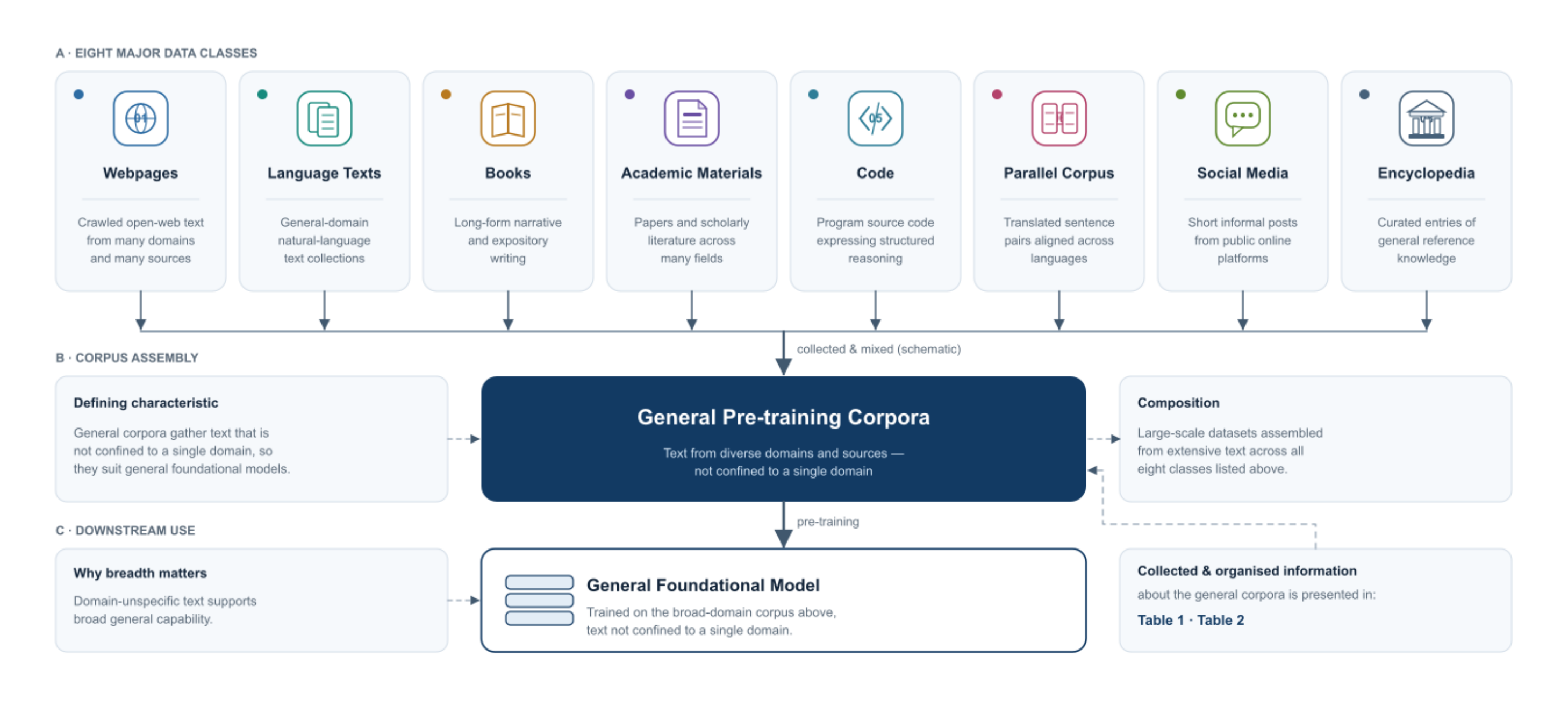}{\textbf{General pretraining corpora~\cite{liu2024datasets}.} FigArchitect arranges the eight data classes in one row and traces them through corpus assembly to foundation model training. The final training label in Codex--Astra has low contrast against its dark background.}{supp:fig:pretraining-corpora}

%% file: appendix/harness_prompts.tex
\subsection{Construction Harness}
\label{sup:harness-prompts}

The controller's system message combines the base instruction, shared runtime guidance, the current phase instruction, and the representation policy. The runtime supplies the current state, available tool definitions, and context-specific guidance. The first user message provides the scientific input. The phase templates use the full harness's automatic asset preparation. In these listings, angle brackets mark fields filled at runtime and lines wrap for display.

\subsubsection{Construction Policy}
\PromptFile{Controller system instruction}{appendix/harness_prompt_text/controller_system.txt}
\PromptFile{Shared runtime guidance}{appendix/harness_prompt_text/runtime_guidance.txt}
\PromptFile{Representation and tool-routing instruction}{appendix/harness_prompt_text/routing_policy.txt}
\PromptFile{Initial controller user message}{appendix/harness_prompt_text/controller_user.txt}
\PromptFile{Contract phase template}{appendix/harness_prompt_text/stage_planning.txt}
\PromptFile{Scene construction phase template}{appendix/harness_prompt_text/stage_building.txt}
\PromptFile{Localized repair phase template}{appendix/harness_prompt_text/stage_repair.txt}
\PromptFile{Per-turn budget message}{appendix/harness_prompt_text/turn_budget.txt}
\PromptFile{Recorded contract-phase advisory context}{appendix/harness_prompt_text/advisory_example.txt}

\subsubsection{Internal Visual Critic and Local Asset Generation}
The critic receives the current rendering and, when available, an audit sheet of candidate icons. The icon prompt fills in the concept from an accepted visual slot. The route identifier \texttt{image2\_icon} refers to Qwen-Image-2.1 in these experiments.

\PromptFile{Internal critic system instruction}{appendix/harness_prompt_text/critic_system.txt}
\PromptFile{Internal critic user message template}{appendix/harness_prompt_text/critic_user.txt}
\PromptFile{Local icon generation template}{appendix/harness_prompt_text/local_icon.txt}
{\raggedright
An icon concept can specify a compound glyph and shared style cues from the accepted text-conditioned contract. The inherited template calls these cues ``source-derived.''\par}
\PromptFile{Local icon concept formatting}{appendix/harness_prompt_text/local_icon_concept.txt}

\subsubsection{Ablation Instructions}
The first two listings give the instructions added for their ablations. The final entry summarizes the feedback shown to the controller under w/o Critic Details.

\PromptFile{Flat Contract}{appendix/harness_prompt_text/ablation_flat.txt}
\PromptFile{Native-only Tools}{appendix/harness_prompt_text/ablation_native_tools.txt}
\subsubsection*{w/o Critic Details (condition summary)}
The controller can inspect the current render, scene and contract fields, target identifiers, and deterministic diagnostics. The critic report withholds detailed issue explanations, failure categories, severity labels, and suggested edits.

%% file: appendix/eval_prompts.tex
\subsection{Evaluation}
\label{supp:eval-prompts}

The listings reproduce the archived evaluator messages and show the order of image inputs. Double braces mark task-specific fields, and bracketed headings label messages and images. The diagnostic prompt retains its original rubric and auxiliary score. The paper counts publication-form and readability constraints from the two severity fields. The printed versions normalize punctuation and spacing and translate placeholder explanations in the diagnostic JSON into English. The source package preserves the original templates.

\PromptFile{CraftBench pointwise evaluator}{appendix/eval_prompt_text/craftbench.txt}
\PromptFile{FigureBench reference-guided pointwise evaluator}{appendix/eval_prompt_text/figurebench.txt}
\PromptFile{Publication-form and readability evaluator}{appendix/eval_prompt_text/constraints.txt}

%% file: appendix/baseline_prompts.tex
\subsection{Baseline Generation}
\label{supp:baseline-prompts}
GPT-6 Astra Direct~\cite{gpt6astra2026}, Qwen Direct~\cite{qwen38flash2026}, and DeepSeek Direct~\cite{deepseek41flash2026} receive the same SVG instructions and the available task title, prompt, and scientific text. Codex--Astra~\cite{codex2025,gpt6astra2026} receives the task message below and uses its coding tools to write and inspect the SVG. AutoFigure-Edit~\cite{autofigure-edit2026} and Crafter~\cite{crafter2026} use their released workflows. Their available archives consist of delivered outputs and resource summaries. Section~\ref{supp:figtree-budget} describes the released FigTree workflow and its one-round generation setting.
\PromptFile{Direct SVG}{appendix/baseline_prompt_text/direct.txt}
\PromptFile{Codex--Astra task message}{appendix/baseline_prompt_text/codex.txt}

%% file: main.bib
@inproceedings{paperbanana2026,
  title = {{PaperBanana: Automating Academic Illustration for AI Scientists}},
  author = {Zhu, Dawei and Meng, Rui and Song, Yale and Wei, Xiyu and Li, Sujian and Pfister, Tomas and Yoon, Jinsung},
  year = {2026},
  booktitle = {Proceedings of the 43rd International Conference on Machine Learning},
  series = {Proceedings of Machine Learning Research},
  volume = {306},
  pages = {167480--167523},
  publisher = {PMLR},
  url = {https://proceedings.mlr.press/v306/zhu26ag.html}
}

@inproceedings{autofigure2026,
  title = {{AutoFigure: Generating and Refining Publication-Ready Scientific Illustrations}},
  author = {Zhu, Minjun and Lin, Zhen and Weng, Yixuan and Lu, Panzhong and Xie, Qiujie and Wei, Yifan and Liu, Sifan and Sun, Qiyao and Zhang, Yue},
  year = {2026},
  booktitle = {The Fourteenth International Conference on Learning Representations},
  url = {https://openreview.net/forum?id=5N3z9JQJKq}
}

@inproceedings{autofigure-edit2026,
  title = {{AutoFigure-Edit: Generating Editable Scientific Illustrations via Reference-Guided Styling}},
  author = {Lin, Zhen and Xie, Qiujie and Zhu, Minjun and Li, Shichen and Sun, Qiyao and Gu, Enhao and Ding, Yiran and Sun, Ke and Guo, Fang and Lu, Panzhong and Ning, Zhiyuan and Weng, Yixuan and Zhang, Yue},
  year = {2026},
  booktitle = {ACL (System Demonstrations)},
  pages = {57--67},
  publisher = {Association for Computational Linguistics},
  doi = {10.18653/v1/2026.acl-demo.6},
  url = {https://aclanthology.org/2026.acl-demo.6/}
}

@article{crafter2026,
  title = {{Crafter: A Multi-Agent Harness for Editable Scientific Figure Generation from Diverse Inputs}},
  author = {Zhao, Haozhe and Si, Shuzheng and Wang, Zhenhailong and Wang, Zheng and Chen, Liang and Li, Xiaotong and Liang, Zhixiang and Sun, Maosong and Zhang, Minjia},
  year = {2026},
  journal = {arXiv preprint arXiv:2605.30611},
  url = {https://arxiv.org/abs/2605.30611}
}

@article{figtree2026,
  title = {{Figures as Programs: Recursive Generation of Editable Scientific Figures}},
  author = {Liu, Yepeng and Dai, Dasen and Liu, Chengzhi and Song, Yiren and Ci, Hai and Zhang, Yu and Zhang, Qi and Shou, Mike Zheng and Wang, Xin Eric and Bu, Yuheng},
  year = {2026},
  journal = {arXiv preprint arXiv:2609.01006},
  url = {https://arxiv.org/abs/2609.01006}
}

@article{scifig2026,
  title = {{SciFig: Towards Automating Editable Figure Generation for Scientific Papers}},
  author = {Huang, Siyuan and Zhou, Yifan and Gao, Yutong and Yin, Zi and Bai, Juyang and Liu, Xinxin and Chellappa, Rama and Lau, Chun Pong and Peng, Cheng and Nag, Sayan and Pramanick, Shraman},
  year = {2026},
  journal = {arXiv preprint arXiv:2601.04390},
  url = {https://arxiv.org/abs/2601.04390}
}

@article{vispainter2025,
  title = {{From Pixels to Paths: A Multi-Agent Framework for Editable Scientific Illustration}},
  author = {Sun, Jianwen and Zhang, Fanrui and Feng, Yukang and Li, Chuanhao and Li, Zizhen and Ai, Jiaxin and Chang, Yifan and Dai, Yu and Zhang, Kaipeng},
  year = {2025},
  journal = {arXiv preprint arXiv:2510.27452},
  url = {https://arxiv.org/abs/2510.27452}
}

@article{see2think2026,
  title = {{See2Think: Do Multimodal Models Really Use Intermediate Visual States?}},
  author = {Yan, Siyu and Yan, Zhuoran and Xu, Haiying and Zhou, Panhao and Chen, Jingyu and Ji, Chenhao and Cao, Shuo and Zhang, Yongheng and Liu, Haoze and Zhang, Siyu and Gu, Xiwen and Liu, Yihao and Wang, Alex Jinpeng},
  year = {2026},
  journal = {arXiv preprint arXiv:2607.26769},
  url = {https://arxiv.org/abs/2607.26769}
}

@inproceedings{figagent2026,
  title = {{Automatic Method Illustration Generation for AI Scientific Papers via Drawing Middleware Creation, Evolution, and Orchestration}},
  author = {Li, Zhuoling and Zhang, Jiarui and Hu, Ping and Kuen, Jason and Gu, Jiuxiang and Rahmani, Hossein and Liu, Jun},
  year = {2026},
  booktitle = {European Conference on Computer Vision},
  url = {https://arxiv.org/abs/2603.29590}
}

@inproceedings{evodesign2026,
  title = {{EvoDesign: Agentic Editable Diagram Creation via Design Expertise Evolution}},
  author = {Wang, Tianfu and Ding, Leilei and Tao, Ziyang and Zhan, Yi and Ma, Zhiyuan and Wu, Wei and Lei, Yuxuan and Wang, Junyang and Xu, Yizhao and Wu, Yin and Hu, Zhengyu and Zhu, Hongyuan and Yuan, Nicholas Jing and Zhang, Yanyong and Xiong, Hui},
  year = {2026},
  booktitle = {Advances in Neural Information Processing Systems},
  url = {https://arxiv.org/abs/2604.09568}
}

@misc{editbanana2026,
  title = {{Edit Banana}},
  author = {{BIT-DataLab}},
  year = {2026},
  howpublished = {GitHub repository},
  url = {https://github.com/BIT-DataLab/Edit-Banana}
}

@inproceedings{automatikz2023,
  title = {{AutomaTikZ}: Text-Guided Synthesis of Scientific Vector Graphics with {TikZ}},
  author = {Belouadi, Jonas and Lauscher, Anne and Eger, Steffen},
  booktitle = {International Conference on Learning Representations (ICLR)},
  year = {2024},
  url = {https://openreview.net/forum?id=v3K5TVP8kZ}
}

@inproceedings{detikzify2024,
  title = {{DeTikZify}: Synthesizing Graphics Programs for Scientific Figures and Sketches with {TikZ}},
  author = {Belouadi, Jonas and Ponzetto, Simone Paolo and Eger, Steffen},
  booktitle = {Advances in Neural Information Processing Systems},
  volume = {37},
  year = {2024},
  url = {https://proceedings.neurips.cc/paper_files/paper/2024/hash/9a8d52eb05eb7b13f54b3d9eada667b7-Abstract-Conference.html}
}

@inproceedings{tikzero2025,
  title = {{TikZero}: Zero-Shot Text-Guided Graphics Program Synthesis},
  author = {Belouadi, Jonas and Ilg, Eddy and Keuper, Margret and Tanaka, Hideki and Utiyama, Masao and Dabre, Raj and Eger, Steffen and Ponzetto, Simone Paolo},
  booktitle = {Proceedings of the IEEE/CVF International Conference on Computer Vision (ICCV)},
  year = {2025},
  url = {https://openaccess.thecvf.com/content/ICCV2025/papers/Belouadi_TikZero_Zero-Shot_Text-Guided_Graphics_Program_Synthesis_ICCV_2025_paper.pdf}
}

@inproceedings{diagramagent2025,
  title = {From Words to Structured Visuals: A Benchmark and Framework for Text-to-Diagram Generation and Editing},
  author = {Wei, Jingxuan and Tan, Cheng and Chen, Qi and Wu, Gaowei and Li, Siyuan and Gao, Zhangyang and Sun, Linzhuang and Yu, Bihui and Guo, Ruifeng},
  booktitle = {Proceedings of the IEEE/CVF Conference on Computer Vision and Pattern Recognition (CVPR)},
  year = {2025},
  url = {https://openaccess.thecvf.com/content/CVPR2025/papers/Wei_From_Words_to_Structured_Visuals_A_Benchmark_and_Framework_for_CVPR_2025_paper.pdf}
}

@inproceedings{anytext2023,
  title = {{AnyText}: Multilingual Visual Text Generation and Editing},
  author = {Tuo, Yuxiang and Xiang, Wangmeng and He, Jun-Yan and Geng, Yifeng and Xie, Xuansong},
  booktitle = {International Conference on Learning Representations (ICLR)},
  year = {2024},
  url = {https://proceedings.iclr.cc/paper_files/paper/2024/hash/fb8e5f198c7a5dcd48860354e38c0edc-Abstract-Conference.html}
}

@inproceedings{geneval2023,
  title = {{GenEval}: An Object-Focused Framework for Evaluating Text-to-Image Alignment},
  author = {Ghosh, Dhruba and Hajishirzi, Hannaneh and Schmidt, Ludwig},
  booktitle = {Advances in Neural Information Processing Systems},
  volume = {36},
  year = {2023},
  url = {https://papers.neurips.cc/paper_files/paper/2023/hash/a3bf71c7c63f0c3bcb7ff67c67b1e7b1-Abstract-Datasets_and_Benchmarks.html}
}

@inproceedings{tifa2023,
  title = {{TIFA}: Accurate and Interpretable Text-to-Image Faithfulness Evaluation with Question Answering},
  author = {Hu, Yushi and Liu, Benlin and Kasai, Jungo and Wang, Yizhong and Ostendorf, Mari and Krishna, Ranjay and Smith, Noah A.},
  booktitle = {Proceedings of the IEEE/CVF International Conference on Computer Vision (ICCV)},
  year = {2023},
  pages = {20406--20417},
  url = {https://openaccess.thecvf.com/content/ICCV2023/html/Hu_TIFA_Accurate_and_Interpretable_Text-to-Image_Faithfulness_Evaluation_with_Question_Answering_ICCV_2023_paper.html}
}

@inproceedings{vqascore2024,
  title = {Evaluating Text-to-Visual Generation with Image-to-Text Generation},
  author = {Lin, Zhiqiu and Pathak, Deepak and Li, Baiqi and Li, Jiayao and Xia, Xide and Neubig, Graham and Zhang, Pengchuan and Ramanan, Deva},
  booktitle = {European Conference on Computer Vision (ECCV)},
  year = {2024},
  url = {https://www.ecva.net/papers/eccv_2024/papers_ECCV/papers/01435.pdf}
}

@article{sridbench2025,
  title = {{SridBench}: Benchmark of Scientific Research Illustration Drawing of Image Generation Model},
  author = {Chang, Yifan and Feng, Yukang and Sun, Jianwen and Ai, Jiaxin and Li, Chuanhao and Zhou, S. Kevin and Zhang, Kaipeng},
  journal = {arXiv preprint arXiv:2505.22126},
  year = {2025},
  url = {https://arxiv.org/abs/2505.22126}
}

@inproceedings{igenbench2026,
  title = {{IGenBench}: Benchmarking the Reliability of Text-to-Infographic Generation},
  author = {Tang, Yinghao and Liu, Xueding and Zhang, Boyuan and Lan, Tingfeng and Xie, Yupeng and Lao, Jiale and Wang, Yiyao and Li, Haoxuan and Gao, Tingting and Pan, Bo and Weng, Luoxuan and Huang, Xiuqi and Zhu, Minfeng and Feng, Yingchaojie and Luo, Yuyu and Chen, Wei},
  booktitle = {ACL},
  year = {2026},
  pages = {36919--36954},
  doi = {10.18653/v1/2026.acl-long.1713},
  url = {https://aclanthology.org/2026.acl-long.1713/}
}

@inproceedings{sciflowbench2026,
  title = {{SciFlow-Bench}: Evaluating Structure-Aware Scientific Diagram Generation via Inverse Parsing},
  author = {Zhang, Tong and Lin, Honglin and Liu, Zhou and Chen, Chong and Zhang, Wentao},
  booktitle = {ACL},
  year = {2026},
  pages = {17747--17765},
  doi = {10.18653/v1/2026.acl-long.807},
  url = {https://aclanthology.org/2026.acl-long.807/}
}

@article{paperbanana-interact2026,
  title = {{PaperBanana-Interact}: Scientific Diagram Refinement with Multi-Turn Human Feedback},
  author = {Wu, Xueqing and Balasubramanian, Ashwin and Li, Bingxuan and Zhu, Dawei and Chang, Kai-Wei and Song, Yale and Song, Yiwen and Meng, Rui and Pfister, Tomas and Peng, Nanyun},
  journal = {arXiv preprint arXiv:2608.30241},
  year = {2026},
  url = {https://arxiv.org/abs/2608.30241}
}

@article{refigbench2026,
  title = {{ReFigBench}: Benchmarking Scientific Figure Reconstruction as Editable {PowerPoint} Artifacts},
  author = {Fan, Liyang and Wei, Chi and Li, Yitai and Bi, Xinping and Chen, Guhong and Sun, Chenghao and Yang, Haoxiang and Li, Qingwen and Yan, Kai and Li, Hong and Li, Bo},
  journal = {arXiv preprint arXiv:2609.18844},
  year = {2026},
  url = {https://arxiv.org/abs/2609.18844}
}

@article{kendall1938,
  title = {A New Measure of Rank Correlation},
  author = {Kendall, M. G.},
  journal = {Biometrika},
  volume = {30},
  number = {1--2},
  pages = {81--93},
  year = {1938},
  doi = {10.1093/biomet/30.1-2.81},
  url = {https://doi.org/10.1093/biomet/30.1-2.81}
}

@book{efron1994,
  title = {An Introduction to the Bootstrap},
  author = {Efron, Bradley and Tibshirani, Robert J.},
  publisher = {Chapman \& Hall},
  year = {1994},
  url = {https://www.routledge.com/An-Introduction-to-the-Bootstrap/Efron-Tibshirani/p/book/9780429246593}
}

@inproceedings{react2023,
  title = {{ReAct}: Synergizing Reasoning and Acting in Language Models},
  author = {Yao, Shunyu and Zhao, Jeffrey and Yu, Dian and Du, Nan and Shafran, Izhak and Narasimhan, Karthik and Cao, Yuan},
  booktitle = {International Conference on Learning Representations (ICLR)},
  year = {2023},
  url = {https://openreview.net/forum?id=WE_vluYUL-X}
}

@inproceedings{codeact2024,
  title = {Executable Code Actions Elicit Better {LLM} Agents},
  author = {Wang, Xingyao and Chen, Yangyi and Yuan, Lifan and Zhang, Yizhe and Li, Yunzhu and Peng, Hao and Ji, Heng},
  booktitle = {Proceedings of the 41st International Conference on Machine Learning},
  volume = {235},
  pages = {50208--50232},
  year = {2024},
  url = {https://proceedings.mlr.press/v235/wang24h.html}
}

@inproceedings{visprog2023,
  title = {Visual Programming: Compositional Visual Reasoning Without Training},
  author = {Gupta, Tanmay and Kembhavi, Aniruddha},
  booktitle = {Proceedings of the IEEE/CVF Conference on Computer Vision and Pattern Recognition (CVPR)},
  pages = {14953--14962},
  year = {2023},
  url = {https://openaccess.thecvf.com/content/CVPR2023/html/Gupta_Visual_Programming_Compositional_Visual_Reasoning_Without_Training_CVPR_2023_paper.html}
}

@inproceedings{matplotagent2024,
  title = {{MatPlotAgent}: Method and Evaluation for {LLM}-Based Agentic Scientific Data Visualization},
  author = {Yang, Zhiyu and Zhou, Zihan and Wang, Shuo and Cong, Xin and Han, Xu and Yan, Yukun and Liu, Zhenghao and Tan, Zhixing and Liu, Pengyuan and Yu, Dong and Liu, Zhiyuan and Shi, Xiaodong and Sun, Maosong},
  booktitle = {Findings of the Association for Computational Linguistics: ACL 2024},
  pages = {11789--11804},
  year = {2024},
  doi = {10.18653/v1/2024.findings-acl.701},
  url = {https://aclanthology.org/2024.findings-acl.701/}
}

@inproceedings{plot2code2025,
  title = {{Plot2Code}: A Comprehensive Benchmark for Evaluating Multi-modal Large Language Models in Code Generation from Scientific Plots},
  author = {Wu, Chengyue and Liang, Zhixuan and Ge, Yixiao and Guo, Qiushan and Lu, Zeyu and Wang, Jiahao and Shan, Ying and Luo, Ping},
  booktitle = {Findings of the Association for Computational Linguistics: NAACL 2025},
  pages = {3006--3028},
  year = {2025},
  doi = {10.18653/v1/2025.findings-naacl.164},
  url = {https://aclanthology.org/2025.findings-naacl.164/}
}

@inproceedings{chartmimic2025,
  title = {{ChartMimic}: Evaluating {LMM}'s Cross-Modal Reasoning Capability via Chart-to-Code Generation},
  author = {Yang, Cheng and Shi, Chufan and Liu, Yaxin and Shui, Bo and Wang, Junjie and Jing, Mohan and Xu, Linran and Zhu, Xinyu and Li, Siheng and Zhang, Yuxiang and Liu, Gongye and Nie, Xiaomei and Cai, Deng and Yang, Yujiu},
  booktitle = {International Conference on Learning Representations (ICLR)},
  year = {2025},
  url = {https://proceedings.iclr.cc/paper_files/paper/2025/hash/42806406dd99e30c3796bc98b2670fa2-Abstract-Conference.html}
}

@misc{qwen38flash2026,
  author = {{Alibaba Cloud}},
  title = {{Qwen3.8-Flash}},
  year = {2026},
  howpublished = {Model Studio documentation},
  url = {https://www.alibabacloud.com/help/en/model-studio/qwen3-8-flash}
}

@misc{gpt6astra2026,
  author = {{OpenAI}},
  title = {{GPT-6 Astra: A New Generation of Intelligence}},
  year = {2026},
  url = {https://openai.com/index/gpt-6-astra/}
}

@misc{codex2025,
  author = {{OpenAI}},
  title = {{Codex CLI}},
  year = {2025},
  howpublished = {GitHub repository},
  url = {https://github.com/openai/codex}
}

@misc{deepseek41flash2026,
  author = {{DeepSeek}},
  title = {{DeepSeek-V4.1-Flash: Smarter, Faster, More Efficient}},
  year = {2026},
  url = {https://api-docs.deepseek.com/news/news260910/}
}

@misc{gemini38flash2026,
  author = {{Google DeepMind}},
  title = {{Gemini 3.8 Flash}},
  year = {2026},
  howpublished = {Model card},
  url = {https://deepmind.google/models/model-cards/gemini-3-8-flash/}
}

@misc{qwenimage21_2026,
  author = {{Qwen Team}},
  title = {{Qwen-Image-2.1}},
  year = {2026},
  howpublished = {Official model card},
  url = {https://huggingface.co/Qwen/Qwen-Image-2.1}
}

@article{kendallsmith1939,
  title = {The Problem of {$m$} Rankings},
  author = {Kendall, M. G. and {Babington Smith}, B.},
  journal = {Annals of Mathematical Statistics},
  volume = {10},
  number = {3},
  pages = {275--287},
  year = {1939},
  doi = {10.1214/aoms/1177732186}
}

@article{diffsf2024,
  title = {{DiffSF}: Diffusion Models for Scene Flow Estimation},
  author = {Zhang, Yushan and Wandt, Bastian and Magnusson, Maria and Felsberg, Michael},
  journal = {arXiv preprint arXiv:2403.05327},
  year = {2024}
}

@inproceedings{qi2023svorf,
  title = {Slot-guided Volumetric Object Radiance Fields},
  author = {Qi, Di and Yang, Tong and Zhang, Xiangyu},
  booktitle = {Advances in Neural Information Processing Systems},
  volume = {36},
  year = {2023},
  url = {https://proceedings.neurips.cc/paper_files/paper/2023/hash/cf66f995883298c4db2f0dcba28fb211-Abstract-Conference.html}
}

@inproceedings{weng2025cycleresearcher,
  title = {{CycleResearcher}: Improving Automated Research via Automated Review},
  author = {Weng, Yixuan and Zhu, Minjun and Bao, Guangsheng and Zhang, Hongbo and Wang, Jindong and Zhang, Yue and Yang, Linyi},
  booktitle = {International Conference on Learning Representations},
  year = {2025},
  url = {https://proceedings.iclr.cc/paper_files/paper/2025/hash/0a48036026dc7946ef6033ae14719cc5-Abstract-Conference.html}
}

@inproceedings{fathi2024koopman,
  title = {Course Correcting {Koopman} Representations},
  author = {Fathi, Mahan and Gehring, Clement and Pilault, Jonathan and Kanaa, David and Bacon, Pierre-Luc and Goroshin, Ross},
  booktitle = {International Conference on Learning Representations},
  year = {2024},
  url = {https://proceedings.iclr.cc/paper_files/paper/2024/file/0429ececfb199efc93182990169e73bb-Paper-Conference.pdf}
}

@article{liu2024datasets,
  title = {Datasets for Large Language Models: A Comprehensive Survey},
  author = {Liu, Yang and Cao, Jiahuan and Liu, Chongyu and Ding, Kai and Jin, Lianwen},
  journal = {arXiv preprint arXiv:2402.18041},
  year = {2024},
  url = {https://arxiv.org/abs/2402.18041}
}

@article{dataevolver2026,
  title = {{DataEvolver}: Self-Evolving Multi-Agent Data Construction for Text-Rich Image Generation},
  author = {Yan, Siyu and Gao, Yizhen and Wang, Yilin and Mao, Dongxing and Wang, Alex Jinpeng},
  journal = {arXiv preprint arXiv:2606.31537},
  year = {2026},
  url = {https://arxiv.org/abs/2606.31537}
}

@article{sagea152026,
  title = {{Sage-A1.5}: From Long-Horizon Execution to Scientific Exploration with Capability Composition},
  author = {Lou, Wenjie and others},
  journal = {arXiv preprint arXiv:2610.28578},
  year = {2026},
  url = {https://arxiv.org/abs/2610.28578}
}

@inproceedings{agentrm2025,
  title = {{AgentRM}: Enhancing Agent Generalization with Reward Modeling},
  author = {Xia, Yu and Fan, Jingru and Chen, Weize and Yan, Siyu and Cong, Xin and Zhang, Zhong and Lu, Yaxi and Lin, Yankai and Liu, Zhiyuan and Sun, Maosong},
  booktitle = {Proceedings of the 63rd Annual Meeting of the Association for Computational Linguistics (Volume 1: Long Papers)},
  pages = {19277--19290},
  publisher = {Association for Computational Linguistics},
  year = {2025},
  doi = {10.18653/v1/2025.acl-long.945},
  url = {https://aclanthology.org/2025.acl-long.945/}
}

@inproceedings{artimuse2026,
  title = {{ArtiMuse}: Fine-Grained Image Aesthetics Assessment with Joint Scoring and Expert-Level Understanding},
  author = {Cao, Shuo and Ma, Nan and Li, Jiayang and Li, Xiaohui and Shao, Lihao and Zhu, Kaiwen and Zhou, Yu and Pu, Yuandong and Wu, Jiarui and Wang, Jiaquan and Qu, Bo and Wang, Wenhai and Qiao, Yu and Yao, Dajuin and Liu, Yihao},
  booktitle = {Proceedings of the IEEE/CVF Conference on Computer Vision and Pattern Recognition},
  pages = {15313--15322},
  year = {2026},
  url = {https://openaccess.thecvf.com/content/CVPR2026/papers/Cao_ArtiMuse_Fine-Grained_Image_Aesthetics_Assessment_with_Joint_Scoring_and_Expert-Level_CVPR_2026_paper.pdf}
}

@inproceedings{unipercept2026,
  title = {{UniPercept}: Towards Unified Perceptual-Level Image Understanding across Aesthetics, Quality, Structure, and Texture},
  author = {Cao, Shuo and Li, Jiayang and Li, Xiaohui and Pu, Yuandong and Zhu, Kaiwen and Gao, Yuanting and Luo, Siqi and Xin, Yi and Qin, Qi and Zhou, Yu and Chen, Xiangyu and Zhang, Wenlong and Fu, Bin and Qiao, Yu and Liu, Yihao},
  booktitle = {Proceedings of the 43rd International Conference on Machine Learning},
  series = {Proceedings of Machine Learning Research},
  volume = {306},
  pages = {11272--11301},
  publisher = {PMLR},
  year = {2026},
  url = {https://proceedings.mlr.press/v306/cao26i.html}
}

@article{loopfit2026,
  title = {{LoopFit}: Retrofitting Pretrained Diffusion Transformers with Recurrent Refinement},
  author = {Lu, Xiaocheng and Li, Haoxi and Du, Dazhao and Han, Tao and Liu, Jian and Chen, Hao and Gu, Bohai and Yan, Siyu and Guo, Jingcai and Zhang, Jie and Guo, Song},
  journal = {arXiv preprint arXiv:2611.32175},
  year = {2026},
  url = {https://arxiv.org/abs/2611.32175}
}
